# AN EFFICIENT FAIRNESS ANALYSIS AND OPTIMIZATION-AWARE HEAT STRESS RISK FORECASTING SYSTEM USING RSDML AND EST-SATRON

**Riddhi Tikoo**

Redmond High School

Redmond, WA, USA

riddhi.tikoo@gmail.com

***Abstract:*** A physiological condition that occurs when the body can’t efficiently regulate its temperature under excessive heat exposure is Heat stress; thus, its early prediction is essential. Yet, existing works didn't investigate whether the model's performance differed among children and adults, athletes and non-athletes, or individuals with varying BMI and fitness levels, causing biased risk predictions. Thus, this paper proposes a fairness analysis and optimization-aware Heat Stress Risk Forecasting (HSRF) system using Reinforcement State Diversity Maximization Learning (RSDML) and Echo State Temporal-Self-Attention Transfer-based Reservoir Optimized Network (EST-SATRON). Firstly, the heat stress data is collected, followed by pre-processing and feature extraction. Next, an OILGAT-based feature-interaction graph is constructed. Afterward, from the constructed graph, the graph attributes are extracted. Next, the extracted features from pre-processed data and the graph are provided as input to both hidden dynamic analysis using HSMEMM and demographic group formation using FCM. Subsequently, by using WSM, a PVI is computed from the grouped demographic data, followed by heat stress risk labelling using Fuzzy Rule (FR). Next, concerning the grouped demographic data, analyzed hidden dynamics outcomes, the computed PVI, and labelled data, the HSRF is performed using EST-SATRON, followed by explainability using SHADCP. Also, fairness analysis and optimization using RSDML is done appropriately. Lastly, cross-validation and testing are performed to evaluate model generalization and performance on unseen data. Thus, the proposed model forecasts heat stress risks with a lower MSE of 0.02107, surpassing existing models.

## 1. INTRODUCTION

Heat-related illnesses are a mounting public health concern under the changing climate, with expanding global temperatures increasing heat exposure [1]. Extreme heat events driven by anthropogenic activities have increasingly affected populations across regions, resulting in extensive heat-related mortality [2]. Thus, heat stress refers to the physiological strain that occurs when the body cannot adequately adjust its temperature under excessive heat exposure, whereas HS demonstrates a severe, life-threatening evolution of heat-related illness characterized by a serious elevation of body temperature [3][4]. Accurately assessing its risk is essential since heat stress is influenced by both environmental and individual factors [5].

For predicting heat-stroke-related outcomes, integrated heat-stress indicators combined with meteorological variables have therefore been investigated [6]. Furthermore, comparative analyses of heat-stress indices have demonstrated varying sensitivity [7]. Here, inappropriate heat-management practices may further increase physiological strain, as certain health agencies caution against fan employ while air temperature surpasses skin temperature [8]. Despite these concerns, conventional heat stress assessment often depends on remote environmental measurements, overlooking individual behavioral variations [9]. Hence, artificial intelligence has increasingly been applied to heat stress management [10]. For instance, to forecast personal heat strain under extremely hot environments, Machine Learning (ML) and Deep Learning (DL) approaches have been employed [11].

Heat exposure can also cause sleep disturbances in the general population [12] and adversely affect immune-system responses in older adults [13]. Hence, forecasting heat exposure and heat stress is important for timely heat stress risk assessment and improved patient protection [14] [15]. Despite these advancements, existing approaches have not examined whether prediction performance remains equitable across demographic and physiological groups, such as children and adults, athletes and non-athletes, or individuals with different BMI and fitness levels. Therefore, a fairness-aware framework for personalized HSRF is proposed to provide individualized heat-stress risk assessment across diverse populations using RSDML and EST-SATRON.

## 1.1 Research Overview

The overview of the research is discussed in this section.

**Research Gap:** Typically, existing heat stress forecasting works mainly focused on maximizing overall forecasting accuracy and did not consider fairness across diverse population groups. Hence, none of the traditional works investigated whether the performance of the model differed among children and adults, athletes and non-athletes, or individuals with varying BMI and fitness levels. The lack of fairness assessment led to biased risk predictions and unequal protection for vulnerable populations.

**Problem Statements:** The problems that occur in the prevailing works are,

- The traditional work [16] showed limited generalizability across diverse demographic groups and varying environmental conditions due to population-specific and climate-specific training datasets.
- The hidden feature variations in vital signs like body temperature, heart rate, and fatigue levels were not captured in conventional work [17], causing delayed risk assessment.
- Most of the traditional works lacked model decision interpretability, making it difficult for healthcare professionals and occupational safety personnel to understand the reasons behind the factors (physiological or environmental) that contributed to heat stress risk.
- The existing work [18] ignored the complex relationships between environmental conditions and physiological signals, such as elevated heart rate under high BMI and high humidity, leading to poor personalization.

**Significance and Scope of this Study:** The proposed system is significant as it develops a fairness-aware HSRF framework with capturing complex feature interactions, demographic variations, and hidden physiological dynamics. Furthermore, the scope of the framework covers

HSRF across diverse demographic groups and environmental conditions, with emphasis on explainable risk forecasting.

**Research Aim and Objectives:** This proposed work aims to develop a fairness-aware system for efficient HSRF across diverse population groups. The major contributions are,

- To model a fairness-aware HSRF framework, RSDML and Fuzzy C-Means (FCM) are employed for fairness analysis and optimization and demographic group formation, respectively.
- Transfer Learning (TL) is incorporated in the EST-SATRON-based HSRF model to improve the generalizability across demographic groups and environmental conditions.
- By using the Hidden State Momentum Evolution Markov Model (HSMEMM), the hidden dynamic analysis is performed to enhance risk assessment.
- The explainability of HSRF results is provided using SHapley Additive Dependency Curvature exPlanations (SHADCP).
- Feature-interaction graph construction is done using Orthogonal Interaction Learning Graph Attention Network (OILGAT) to capture the complex interactions among physiological and environmental conditions.

The paper is prearranged as: related work is reviewed in Section 2, the proposed system is outlined in Section 3, the results and discussion are presented in Section 4, and Section 5 concludes the paper with recommendations for upcoming research.

## 2. LITERATURE SURVEY

[19] presented an intelligent prediction framework for climate change impacts on heatstroke individuals with the longer-term heat adaptation effect. By transforming the present geographical alterations in heat adaptation to future temporal heat adaptation employing an exponential model with a cumulative distribution function-centric downscaling technique, heatstroke was predicted. This framework was generalized well enough to handle diverse environmental conditions and demographics. Nevertheless, this model heavily relied on static or fixed risk assessment thresholds, degrading the model’s performance under rapid climate changes.

[20] developed a ML-centric analysis and prediction of meteorological factors as well as urban heatstroke diseases. By utilizing the distributed lag non-linear model, the lagged effect of meteorological factors on heatstroke incidence was analyzed. Likewise, techniques like regression decision tree, random forest, gradient boosting tree, and long short-term memory were employed to predict heatstroke diseases. This framework had better reliability with a minimum root mean square error (3.77). Yet, this approach had suboptimal decisions owing to the inclusion of a limited set of meteorological indicators.

[21] recognised an effective model named risk factor assessment and predictive framework for sequelae of heat stroke with cerebellar dysfunction. To detect the risk factors related to sequelae along with cerebellar dysfunction, regression-based models, including logistic regression, were utilized. This framework assisted clinicians in early identification of HS patients at risk for sequelae. But, this model was not generalized well enough to support limited sequelae characteristics, showing poor reliability.

[22] suggested a stroke heat risk prediction framework for improved health assistances. Here, meteorological and stroke mortality data were analyzed using time-series techniques to reveal a nonlinear temperature-mortality relation. This method was designed to prevent heat-related stroke risk under climate change. However, this approach lacked spatial along with temporal coverage of local meteorological station data, thus resulting in poor prediction accuracy.

[23] examined an ML-centric daily acute ischemic stroke admissions forecasting based on weather data. This model utilized techniques, such as Poisson regression, boosted generalized additive models, support vector machines, random forest, together with extreme gradient boosting, to perform acute ischemic stroke admissions prediction. Therefore, the technique had high generalizability in effective heat stroke forecasting. But, this framework had considerable computational overhead owing to the inclusion of numerous prediction models.

[16] propounded an outdoor heatstroke morbidity modeling framework for urban climate adaptation strategy improvement. Here, an outdoor heatstroke risk model was constructed by using the population-weighted average of morbidity-related factors. For heatstroke risk assessment, a Generalized Additive Model (GAM) and a street-tree model were employed. This model had the highest accuracy and minimum error rate. Nevertheless, this framework had poor

adaptability because it struggled to handle diverse environmental conditions and demographic groups.

[17] scrutinized an ML framework for heat stroke prediction. Initially, environmental and physiological data were gathered from publicly available sources and then subjected to pre-processing, feature extraction, and feature selection. To forecast the heat stroke risk, the ML algorithms, such as decision tree, random forest, logistic regression, along with light gradient boosting machine, were employed. This model obtained more reliable forecasting outcomes owing to the rich set of features. Yet, this framework didn’t capture hidden feature variations in physiological responses, thus resulting in inaccurate risk evaluation.

[18] applied an enhanced and trustworthy heatstroke prediction framework based on a multi-center data-driven strategy. To perform heatstroke prediction, nine ML algorithms, including K-Nearest Neighbors (KNN), Logistic Regression (LR), together with Naive Bayes (NB), were established. Here, the SHapley Additive exPlanations (SHAP) was utilized to provide detailed insight into the prediction results, ensuring the model’s transparency. This model had better generalizability and effectiveness. Yet, this framework offered limited personalized interventions owing to the lack of complex relationship analysis between environmental factors.

[24] recognised a context-aware sensing framework for real-time heatstroke risk assessment based on a mobile regression framework and Wet Bulb Globe Temperature (WBGT) devices. Here, algorithms like random forest and other regression variants were utilized for heatstroke risk assessment. This approach ensured a scalable and cost-effectual solution for HS assessment. However, this framework relied on HS forecasting rather than providing feedback loops, thus degrading the model’s learning ability.

[25] developed an HS prediction framework based on fused ML with a cascaded Lévy flight optimization approach. Initially, the meteorological and physical factors were collected and then pre-processed for normalization and feature selection using principal component analysis. Based on the selected features, algorithms like gradient boosting methods, support vector machines, along with random forests were utilized for HS forecasting. Meanwhile, the cascaded Lévy flight optimization algorithm was utilized to fine-tune the model parameters for superior performance. Yet, this model incurred significant time complexity owing to the iterative data handling process.

## 3. PROPOSED METHODOLOGY FOR FAIRNESS-AWARE HEAT STRESS RISK FORECASTING

Here, the fairness-aware HSRF framework is presented. This helps to provide personalized and interpretable HSRF across diverse population groups. The proposed system’s pictorial illustration is displayed in Figure 1.

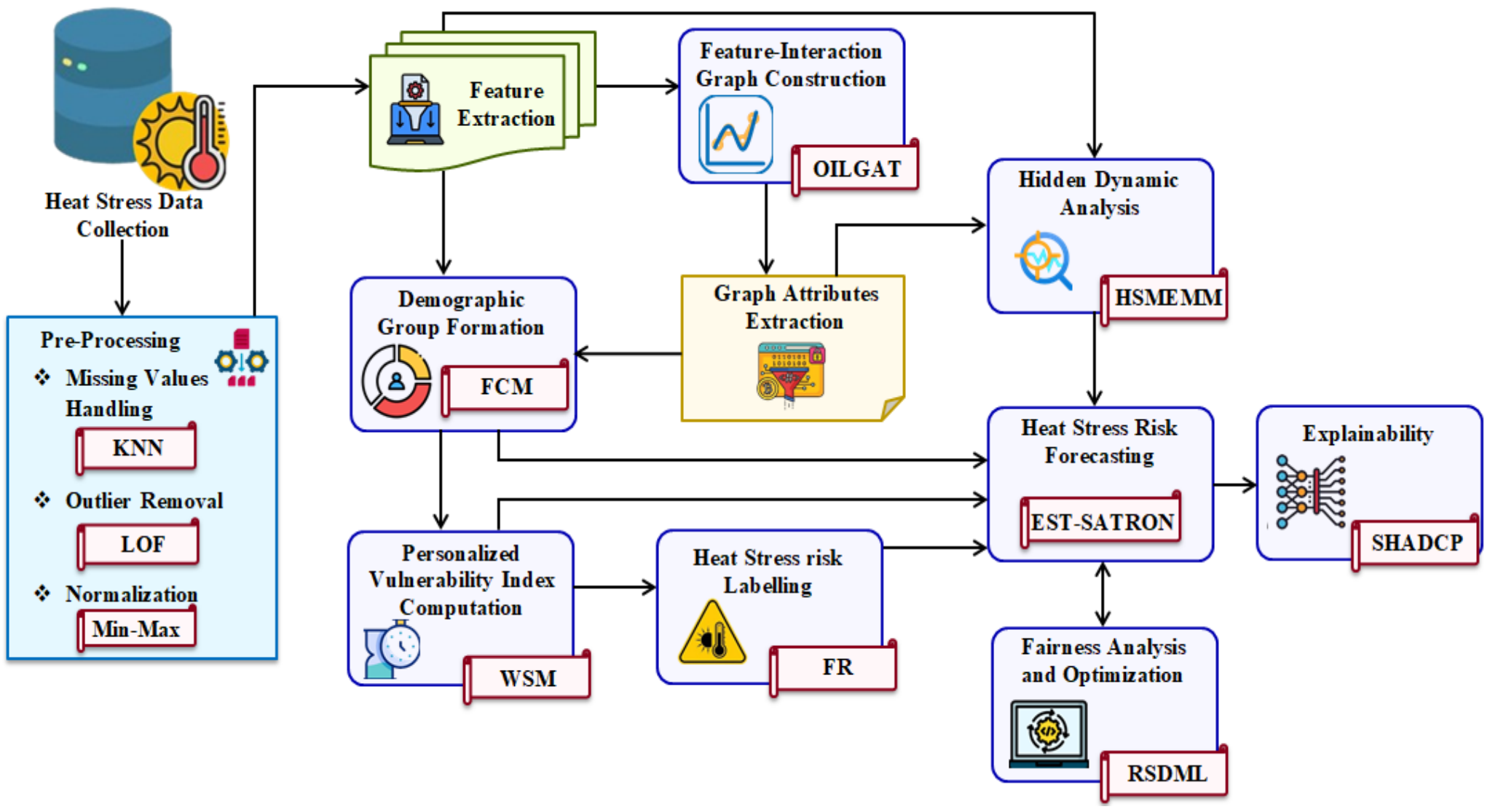

**Figure 1:** Pictorial Illustration of the Proposed Fairness-Aware Heat Stress Risk Forecasting System

## 3.1 Heat Stress Data Collection

Initially, the heat stress data $(H)$ are collected from the publicly available HS dataset.

$$H = \left\{H^1, H^2, H^3, □ □ , H^s\right\} \tag{1}$$

Where, $(s)$ exemplifies the maximum count of $(H)$. The data includes environmental, physiological, health-related, and demographic features associated with heat stress assessment.

## 3.2 Pre-Processing

Next, to augment the quality of $(H)$, the following pre-processing steps are performed.

a) **Missing Values Handling**

Firstly, the missing values in $(H)$ are imputed using K-Nearest Neighbour (KNN) to reduce biased outcomes. KNN imputes missing values utilizing the most similar samples, thus aiding in maintaining the underlying data distribution. Here, to identify the unavailable feature values in $(H)$ that require imputation, the missing entries are detected. Next, the Euclidean distance $E\left(H^s, H^r\right)$ between $(s)^{th}$ and $(r)^{th}$ sample of $(H)$ is calculated to measure the similarity between them.

$$E\left(H^{s}, H^{r}\right) = \sqrt{\sum_{o=1}^{o'} \left(H^{so} - H^{ro}\right)^{2}} \tag{2}$$

Here, $(o, o')$ imply the feature index and number of features in $(H)$, respectively. Thereafter, $E\left(H^{s}, H^{r}\right)$ is sorted in ascending order to arrange samples from nearest to farthest, followed by top $(K)$ nearest neighbour selection concerning the smallest sorted distance values. Further, the missing values are estimated using the corresponding feature values of $(K)$ nearest neighbours.

$$M = \frac{1}{K} \sum_{s'=1}^{K} H^{(s')o} \tag{3}$$

Where, $(M)$ specifies the estimated missing value and $(s')$ specifies the neighbour index. Hence, the missing values are replaced with $(M)$, resulting in the imputed dataset $\left(M^{imp}\right)$.

### b) **Outlier Removal**

Subsequently, the outliers that distort the learned patterns in $\left(M^{imp}\right)$ are identified and removed using Local Outlier Factor (LOF). LOF detects local anomalies by comparing each data point with the density of its neighbours, thereby preserving valid samples. Initially, the similarity $\left(T^{sim}\right)$ between two data samples $\left(M_{1}^{imp}, M_{2}^{imp}\right)$ in $\left(M^{imp}\right)$ is calculated to determine the nearest neighbors $(N)$.

$$T^{sim}\left(M_{1}^{imp}, M_{2}^{imp}\right) = \sqrt{\sum \left(M_{1}^{imp} - M_{2}^{imp}\right)^{2}}; \quad \left(M_{1}^{imp}, M_{2}^{imp}\right) \in M^{imp} \tag{4}$$

Next, the reachability distance $\left(\nu^{reach}\right)$ is computed for each $\left(M^{imp}\right)$ and its $(N)$ to provide the maximum distance between $\left(M_1^{imp}, M_2^{imp}\right)$ and K-distance $\left(K'_{dis}\right)$.

$$\nu^{reach}\left(M_1^{imp}, M_2^{imp}\right) = \max\left(K'_{dis}\left(M_2^{imp}\right), T^{sim}\left(M_1^{imp}, M_2^{imp}\right)\right) \tag{5}$$

Thereafter, to measure the density around each $\left(M^{imp}\right)$ concerning $\left(\nu^{reach}\right)$, the local reachability distance $\left(\nu^{loc}\right)$ is computed.

$$\nu^{loc}\left(M_1^{imp}\right) = \left[\frac{\left|N\left(M_1^{imp}\right)\right|}{\sum_{M_1^{imp} \in N\left(M_1^{imp}\right)} \nu^{reach}\left(M_1^{imp}, M_2^{imp}\right)}\right] \tag{6}$$

After that, by computing the LOF score $\left(L^{LOF}\right)$ for each $\left(M^{imp}\right)$, the outliers are detected and removed, thereby producing the outlier-removed data $(\varsigma)$.

$$L^{LOF} = \frac{1}{\left|N\left(M_1^{imp}\right)\right|} \sum_{M_2^{imp} \in N\left(M_1^{imp}\right)} \frac{\nu^{loc}\left(M_2^{imp}\right)}{\nu^{loc}\left(M_1^{imp}\right)} \tag{7}$$

Hence, the outliers are removed efficiently.

### c) Normalization

Then, $(\varsigma)$ are normalized using Min-Max normalization to scale them into a common range, ensuring balanced learning. Min-Max prevents features with large numerical values from dominating those with smaller values.

$$P = \frac{\varsigma - \min(\varsigma)}{\min(\varsigma) - \max(\varsigma)} \tag{8}$$

Where, $(\min(\varsigma), \max(\varsigma))$ demonstrate the minimum as well as maximum values of $(\varsigma)$, correspondingly. Therefore, the normalized/pre-processed data is exemplified as $(P)$.

## 3.3 Feature Extraction

Next, to enhance the forecasting model’s performance, the features $(\Psi)$ like daily digested water (L), time of year (month), cardiovascular disease history, dehydration, Heat Index (HI), diastolic Blood Pressure (BP), environmental temperature (C), sickle cell trait, systolic BP, weight (kg), patient temperature, rectal temperature (deg C), relative humidity, exposure to sun, BMI, exertional vs classic, barometric pressure, heart/pulse rate (b/min), age, skin color (flushed, pale, cyatonic), sweating, nationality, sex, strenuous exercise, hot/dry skin, and time of day, are extracted from $(P)$.

## 3.4 Feature-Interaction Graph Construction

Afterward, from $(\Psi)$, the complex relationships among them are discovered using OILGAT-based feature-interaction graph construction. Graph Attention Network (GAT) learns feature dependencies to identify the most important feature interactions by assigning attention coefficients to neighbouring nodes. However, increasing graph layers makes node representations similar, reducing the ability to capture discriminative feature interactions. Hence, Orthogonal Interaction Learning (OIL) is utilized. OIL forces GAT layers to learn different interaction patterns instead of repeatedly propagating similar neighbourhood information.

**Input Layer:** Firstly, each $(\Psi)$ is represented as a graph node (features) for graph-based learning. So, a graph $(\kappa)$ is constructed as,

$$\kappa = \left(V, \tilde{E}\right) \tag{9}$$

Here, $\left(V, \tilde{E}\right)$ are the nodes and edges (relationships between nodes), respectively.

**Linear Node Feature Transformation:** Then, the node features $\left(V^{feat}\right)$ in $(\kappa)$ are projected into a higher-dimensional space for attention computation using a learnable weight matrix $\left(\psi_h^{weight}\right)$.

$$\wp_h^v = \psi_h^{weight} \bullet V^{feat} \tag{10}$$

Where, $\left(\wp_h^v\right)$ exemplifies the $(v)^{th}$ number of transformed node feature vectors for head $(h)$.

**GAT Layer:** In the GAT layer, the attention score $\left(\hat{A}^{att}\right)$ is calculated to estimate the importance of neighbouring node $\left(V'^{node}\right)$ and node $\left(V^{node}\right)$ in $(V)$.

$$\hat{A}^{att} = \text{LeakyReLU}\left(k^{trans}\left\lfloor V'^{node} \middle\| V^{node} \right\rfloor\right) \tag{11}$$

Here, $(\text{LeakyReLU})$ determines the Leaky Rectified Linear Unit activation function, and $\left(k^{trans}\right)$ specifies the transpose of the learnable attention vector. Subsequently, the normalized attention coefficient $\left(\hat{A}_{nor}^{att}\right)$ is determined to convert $\left(\hat{A}^{att}\right)$ into attention weights.

$$\hat{A}^{att}_{nor} = \frac{\exp\left(\hat{A}^{att}\right)}{\sum \exp\left(\hat{A}^{att}\right)} \tag{12}$$

Where, $(\exp)$ represents the exponential function. Further, the aggregated outcome (i.e., updated node representations) $\left(\aleph^{agg}\right)$ is obtained by performing aggregation while providing greater importance to highly relevant nodes. Then, multi-head attention is performed using multiple attention heads to capture diverse relationships.

**OIL:** Next, OIL is applied after each GAT layer to capture discriminative feature interactions. Thus, this preserves feature diversity and prevents node embeddings from becoming identical.

$$L = \left\| \varpi_l^{tran} - \varpi_{l-1} \right\|_{\tilde{\rho}}^{2} \tag{13}$$

Here, $(L)$ is the orthogonality loss, $\left(\varpi_l, \varpi_{l-1}\right)$ specify the weight matrix of the current GAT layer $(l)$ as well as previous GAT layer $(l-1)$, respectively, $\left(\varpi_l^{tran}\right)$ is the transpose of $\left(\varpi_l\right)$, and $(\tilde{\rho})$ defines the Frobenius norm.

**Output Layer:** Finally, after applying OIL to all GAT layers, the representations from the multiple attention heads are concatenated to obtain the final graph-enhanced feature representation $(I)$.

## 3.5 Graph Attributes Extraction

After graph construction, from $(I)$, the graph attributes $(\xi)$ like, patient Identification (ID), weighted degree, degree centrality, in-degree, out-degree, betweenness centrality, eigenvector centrality, closeness centrality, pagerank score, harmonic centrality, katz centrality, local clustering coefficient, triangle count, community membership, k-core number, community size, average neighbor degree, node activity score, eccentricity, common neighbor count, average shortest path, jaccard similarity, edge betweenness centrality, adamic-adar index, graph density, graph diameter, average path length, graph radius, node connectivity, modularity score, edge connectivity, assorativity coefficient, spectral radius, algebraic connectivity, graph entropy, laplacian energy, network efficiency, adjacency eigenvalue max, adjacency eigenvalue mean, laplacian eigenvalue mean, laplacian eigenvalue max, edge weight standard, edge weight mean, edge weight max, and edge weight min, are extracted to characterize patterns for HSRF.

## 3.6 Demographic Group Formation

Meanwhile, concerning $(\Psi)$ and $(\xi)$, the demographic group formation is performed using FCM clustering to enhance fairness-aware learning. Here, $(\Psi)$ and $(\xi)$, denoted as $(G)$, are grouped based on age and BMI. FCM handles overlapping clusters with uncertain demographic characteristics via soft membership values, resulting in a fairness-aware population group.

- Firstly, the membership matrix $U = [\tilde{u}_{zc}]$ and FCM parameters like number of clusters $(\tilde{C})$, fuzziness parameter $(m)$, and convergence threshold (□) are initialized regarding $(G)$. Here, $(\tilde{u}_{zc})$ indicates the membership of sample $(z)$ in cluster $(c)$.

- ❖ Next, the centre of each cluster is calculated to determine the representative feature vector, obtaining cluster centre $(\upsilon_c)$.

$$\upsilon_c = \frac{\sum_{z=1}^{z'} \tilde{u}_{zc}^{m} G_z}{\sum_{z=1}^{z'} \tilde{u}_{zc}^{m}}, \quad c = 1,2,□ □ ,\tilde{C} \tag{14}$$

Where, $(z')$ is the maximum number of $(\upsilon_c)$ in $(G)$.

- ❖ Subsequently, the Euclidean distance between $(G_z)$ and $(\upsilon_c)$, denoted as $E'(G_z, \upsilon_c)$, is calculated to measure their similarity.

$$E'(G_z, \upsilon_c) = \left\| G_z - \upsilon_c \right\| \tag{15}$$

- ❖ Then, $(U)$ is updated to assign a soft membership value to each $(G_z)$ according to its $E'(G_z, \upsilon_c)$ from $(\upsilon_c)$.

$$\tilde{u}_{zc}^{up} = \frac{1}{\sum_{b=1}^{\tilde{C}} \left( \frac{E'(G_z - \upsilon_c)}{E'(G_z - \upsilon_b)} \right)^{2/m-1}} \tag{16}$$

Where, $(\tilde{u}_{zc}^{up})$ exemplifies the updated membership values and $(b)$ is the comparison cluster index.

❖ Moreover, $\left(\tilde{u}_{zc}^{up}\right)$ is compared with $\left(\tilde{u}_{zc}\right)$ to determine whether the clustering has stabilized. If the condition specified in equation (17) is not satisfied, then the steps are repeated.

$$\left\| \tilde{u}_{zc}^{up} - \tilde{u}_{zc} \right\| < □ \tag{17}$$

❖ After convergence, each data point is assigned to the cluster having the highest membership value based on age and BMI features, thereby forming the demographic groups $(D)$.

Therefore, the proposed model forms $(D)$ based on age and BMI, thereby enabling fairness analysis among children and adults, athletes and non-athletes with different fitness levels, and individuals with varying BMI and fitness levels.

## 3.7 Personalized Vulnerability Index Computation

Thereafter, a PVI $(\Im)$ is computed from $(D)$ using the Weighted Sum Method (WSM) to provide a personalized risk assessment. WSM efficiently assigns different importance levels to features, thus ensuring that more influential factors contribute more strongly to the vulnerability assessment. Here, each feature in $(D)$ contributes proportionally to the final vulnerability score, enabling the integration of multiple physiological and environmental characteristics into a unified risk measure.

**Step-1:** Initially, the alternative (person whose vulnerability is being evaluated) and criteria (vulnerability factor used to calculate $(\Im)$ ) are defined from $(D)$ to construct the decision matrix $(Q^{mat})$.

**Step-2:** Further, to bring all criteria to a common scale, $(Q^{mat})$ is normalized, thereby producing the normalized matrix $(\tilde{Q})$.

**Step-3:** Next, criterion weights $(w)$ are assigned to represent the relative importance of each criterion. Lastly, $(\Im)$ is calculated by multiplying $(\tilde{Q})$ by its corresponding $(w)$ and summing.

$$\Im = \sum_{p=1}^{p'} w_p \tilde{Q}_p \tag{18}$$

Where, $(p, p')$ are the index and maximum number of criteria, respectively. Here, higher $(\Im)$ values indicate greater susceptibility to heat stress.

## 3.8 Heat Stress Risk Labelling

After computing $(\Im)$, the heat stress risk labelling is done using FR. FR efficiently models uncertainty and non-linear relationships by representing knowledge via linguistic if-then rules. Initially, $(\Im)$ is converted into fuzzy membership values $(J^{fuz})$ using the triangular membership function $(\Delta^{tri})$.

$$J^{fuz} \rightarrow \Delta^{tri}\left(\Im; n, n', n''\right) = \begin{cases} 0, & \Im \leq n \\ \dfrac{\Im - n}{n' - n}, & n \leq \Im \leq n' \\ \dfrac{n'' - \Im}{n'' - n'}, & n' \leq \Im \leq n'' \\ 0, & \Im \geq n''' \end{cases} \tag{19}$$

Where, $(n, n', n'')$ exemplify the lower, middle, and upper parameters of $(\Delta^{tri})$, correspondingly. After fuzzification, the fuzzy rules $(\psi^{rules})$ are generated concerning $(\Im)$, HI $(▯)$, Patient Temperature $(\wp)$, Environmental Temperature $(B)$, and Heart/Pulse Rate $(R)$.

$$\psi^{rules} = \begin{cases} \text{if } \Im \text{ is high and } ▯ \text{ is high,} & \text{then extreme } Q' \\ \text{if } \wp \text{ is high and } B \text{ is high,} & \text{then extreme } Q' \\ \text{if } R \text{ is high and } \Im \text{ is high,} & \text{then high } Q' \\ \text{if } ▯ \text{ is high and } \wp \text{ is high,} & \text{then high } Q' \\ \text{if } B \text{ is high and } \Im \text{ is medium,} & \text{then high } Q' \\ \text{if } \Im \text{ is medium and } ▯ \text{ is medium,} & \text{then medium } Q' \\ \text{if } \wp \text{ is medium and } B \text{ is medium,} & \text{then medium } Q' \\ \text{if } R \text{ is medium and } \Im \text{ is medium,} & \text{then medium } Q' \\ \text{if } \Im \text{ is low and } B \text{ is low,} & \text{then low } Q' \\ \text{if } ▯ \text{ is low and } \wp \text{ is low,} & \text{then low } Q' \end{cases} \tag{20}$$

Here, $(Q')$ specifies the heat stress risk. Next, to determine the activation strength of each $(\psi^{rules})$, firing strength $(\omega^{fire})$ is analyzed. Concurrently, rule aggregation is performed, producing the aggregated rules outcome $(\omega^{agg})$. Finally, to obtain the final numerical heat stress risk $(Z)$ from $(\omega^{agg})$, defuzzification is performed.

$$Z = \frac{\sum \omega^{agg} \bullet \Delta^{tri}\left(\omega^{agg}\right)}{\sum \Delta^{tri}\left(\omega^{agg}\right)} \tag{21}$$

Therefore, $(Z)$ (i.e., labelled heat stress risk levels) determines whether the heat stress risk is extreme, high, medium, or low.

### 3.9 Hidden Dynamic Analysis

Next, the hidden variations among $(\Psi)$ and $(\xi)$ (i.e., $(G)$ ) are analysed using HSMEMM to capture hidden feature variations. A Hidden Markov Model (HMM) represents unobservable or hidden states in $(G)$ for the identification of intrinsic system dynamics that can’t be computed directly. Yet, it models state transitions using linear probabilistic relationships and fails to capture complex non-linear interactions present in the data, leading to inaccurate hidden state estimation. So, State Momentum Evolution (SME) is utilized to determine the current hidden state primarily from the immediately preceding state, capturing complex nonlinear evolution patterns.

**Step-1:** Primarily, $(G)$ is used as the observed sequence $(O_q)$ at time $(q)$. Then, the hidden state $(S_q)$ is defined to represent the underlying dynamic states that can’t be directly observed from $(G)$. Here, SME is applied to provide accurate hidden state estimation. SME introduces a momentum term that quantifies the direction and rate of hidden-state progression across multiple time steps. By doing so, the momentum-adjusted hidden state estimate $(\hat{S}_q)$ is obtained.

$$\hat{S}_q = S_{q-1} + \iota \, \Theta_q^{mom} \tag{22}$$

$$\Theta_q^{mom} = S_{q-1} - S_{q-2} \tag{23}$$

Where, $\left(\Theta_q^{mom}, \iota\right)$ imply the state momentum at $(q)$ and the control momentum factor, respectively, and $\left(S_{q-1}, S_{q-2}\right)$ refer to the hidden state at the previous and two previous time steps, correspondingly.

**Step-2:** Further, HSMEMM parameters, including initial state probability $(\pi_i)$, state transition probability $\left(\tilde{A}_{ij}\right)$, and emission probability $\left(\hat{B}_j\left(O_q\right)\right)$, are initialized. Here, $(i, j)$ specify the states in $\left(\hat{S}_q\right)$.

**Step-3:** Then, the probability of $\left(O_q\right)$ is computed using the forward algorithm via initialization, induction, and termination, as equated in equations (24), (25), and (26), respectively.

$$F_{for}^{1}(i) = \pi_i\left(\hat{B}_i\left(O_1\right)\right) \tag{24}$$

$$F_{for}^{q+1}(j) = \left[\sum_{i=1}^{i'} F_{for}^{q}(j) \bullet \tilde{A}_{ij}\right] \bullet \hat{B}_j\left(O_{q+1}\right) \tag{25}$$

$$\tilde{P}\left(O_q \middle| \lambda''\right) = \sum_{i=1}^{i'} F_{for}^{\hat{q}}(i) \tag{26}$$

Where, $F_{for}^{1}(i)$ denotes the initial forward probability for $\left(\hat{S}_i\right)$, $\hat{B}_i\left(O_1\right)$ represents the probability of observing the first observation $\left(O_1\right)$ in $\left(\hat{S}_i\right)$, $\left(F_{for}^{q+1}(j), F_{for}^{q}(j)\right)$ indicate the next and current forward probability at $\left(\hat{S}_j\right)$ and $\left(\hat{S}_i\right)$, respectively, $(i')$ is the maximum number of hidden states, $\hat{B}_j(O_{q+1})$ specifies the emission probability at next $(O_q)$, $(\hat{q})$ denotes the final observation time, and $\tilde{P}(O_q|\lambda'')$ determines the probability of $(O_q)$ with model parameters $(\lambda'')$.

**Step-4:** Subsequently, the backward algorithm is applied to calculate the probability of remaining $(O_q)$.

$$B_{back}^{q}(i) = \sum_{j=1}^{i'} \tilde{A}_{ij} \hat{B}_j(O_{q+1}) B_{back}^{q+1}(j) \tag{27}$$

Where, $(B_{back}^{q}(i), B_{back}^{q+1}(j))$ are the current and next backward probabilities for $(\hat{S}_i)$ and $(\hat{S}_j)$, respectively.

**Step-5:** Next, the Baum-Welch algorithm utilizes $F_{for}^{q}(j)$ and $B_{back}^{q}(i)$ to update the HSMEMM parameters.

**Step-6:** Once the Baum-Welch obtains the optimized $(\pi_i)$, $(\tilde{A}_{ij})$, and $(\hat{B}_j(O_q))$, Viterbi is used to find the most likely hidden-state sequence. Then, backtracking is done to obtain the most corresponding state probabilities, producing the hidden dynamic analysis outcomes (i.e., hidden patterns) $(\Xi)$.

## 3.10 Heat Stress Risk Forecasting

In this phase, based on $(\Xi)$, $(Z)$, $(\Im)$, and $(D)$, denoted as $(\Phi)$, the heat stress risk is forecasted using EST-SATRON to enable early identification of heat stress risk levels. Echo

State Network (ESN) enables effective modelling of long-term temporal dependencies and nonlinear dynamics while reducing computational complexity. Nonetheless, ESN is highly sensitive to reservoir parameters. Inappropriate parameter settings result in unstable reservoir dynamics, degrading forecasting accuracy. Therefore, Temporal Self-Attention-based Reservoir Optimization (TSARO), which computes temporal attention scores to automatically adjust the parameters, is employed. Furthermore, TL is incorporated into ESN, which transfers Learned Knowledge (LK) from a source domain to the target task, enabling effective learning even with limited training samples. Figure 2 presents the diagrammatic representation of EST-SATRON.

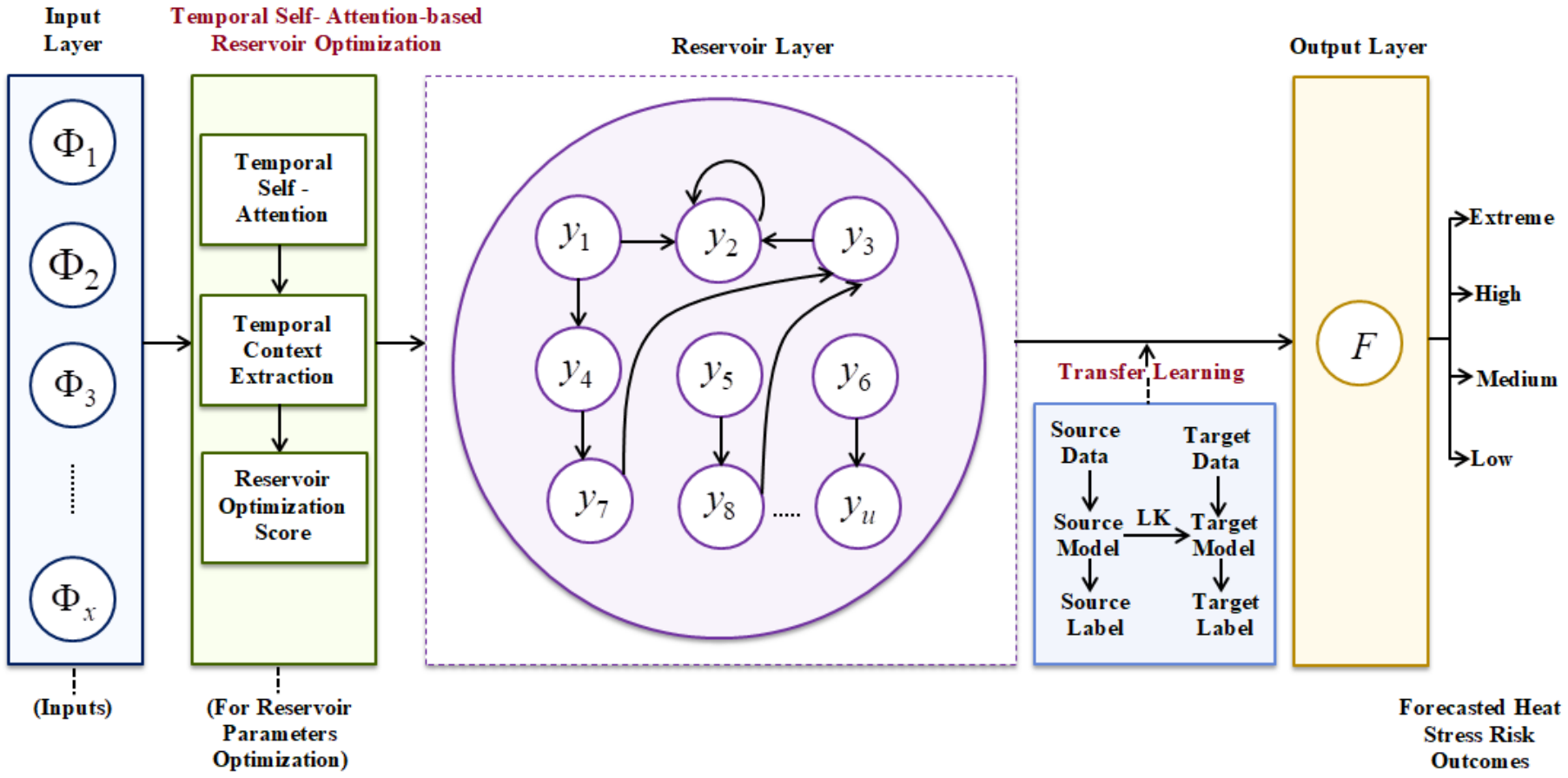

**Figure 2:** Diagrammatic Illustration of the Proposed EST-SATRON for Heat Stress Risk Forecasting

- **Input Layer**

Initially, the input layer receives the $(x)$ number of $(\Phi)$ and forwards it to the TSARO for temporal processing.

- **TSARO**

Now, TSARO determines the importance of different temporal regions and utilizes attention details to adapt to reservoir parameters. So, the reservoir parameters (like reservoir size $\left(x^{size}\right)$ (number of reservoir neurons), spectral radius, input scaling, sparsity level $\left(x^{lev}\right)$, and leakage rate) are updated using TSARO. To do so, the reservoir optimization score $\left(R^{score}\right)$ is calculated via the temporal self-attention and context extraction.

$$Y^{att} = \frac{\exp(\Phi)}{\sum \exp(\Phi)} \left( \frac{\Omega \tilde{\Omega}^{trans}}{\sqrt{\tilde{\Omega}^{dim}}} \right) \tag{28}$$

$$Y^{con} = Y^{att} \bullet \Omega^{val} \tag{29}$$

$$R^{score} = \frac{1}{1 + \exp(-\Phi)} \left( \omega^{weight} \bullet Y^{con} + b^{bias} \right) \tag{30}$$

Here, $\left(Y^{att}, Y^{con}\right)$ specify the temporal attention matrix and temporal context vector, respectively, $\left(\omega^{weight}, b^{bias}\right)$ represent the learnable weight and bias, respectively, and $\left(\Omega, \tilde{\Omega}^{trans}, \tilde{\Omega}^{dim}, \Omega^{val}\right)$ indicate the query, key transpose, key dimension, and value matrix, respectively. Now, the adaptive spectral radius $\left(\xi_q^{spec}\right)$, leakage rate $\left(\lambda_q^{learn}\right)$, and input scaling $\left(I_q^{scale}\right)$ are obtained.

$$\xi_q^{spec} = \tilde{a}_{min} + R^{score}\left(\tilde{a}_{max} - \tilde{a}_{min}\right) \tag{31}$$

$$\lambda_q^{learn} = \lambda_{max} - R^{score}\left(\lambda_{max} - \lambda_{min}\right) \tag{32}$$

$$I_q^{scale} = \tilde{I}_{min} + R^{score}\left(\tilde{I}_{max} - \tilde{I}_{min}\right) \tag{33}$$

Where, $\left(\tilde{a}_{max}, \tilde{a}_{min}\right)$ are the maximum and minimum radii, respectively, $\left(\lambda_{max}, \lambda_{min}\right)$ define the maximum and minimum leakage rate, correspondingly, and $\left(\tilde{I}_{max}, \tilde{I}_{min}\right)$ symbolize the maximum and minimum input scaling, respectively. Here, $\left(x^{size}\right)$ is determined based on the input dimension, and $\left(x^{lev}\right)$ (controls the proportion of their non-zero connections) is optimized according to the selected $\left(x^{size}\right)$.

- **Reservoir Layer**

The reservoir is a pool of interconnected neurons that helps to retain the information over time $(q)$. The updated reservoir state $y(q+1)$ is equated as,

$$y(q+1) = \left(1 - \lambda_q^{learn}\right) y(q) + \lambda_q^{learn} \tanh\left(I_q^{scale} W_{in} \Phi(q+1) + \xi_q^{spec} W_{res} y(q)\right) \tag{34}$$

$$\tanh = \frac{\exp(\Phi) - \exp(-\Phi)}{\exp(\Phi) + \exp(-\Phi)} \tag{35}$$

Where, $(\tanh)$ implies the hyperbolic tangent activation function, as well as $(W_{in}, W_{res})$ signify the input and reservoir weight matrix, correspondingly. Here, the $(u)$ number of reservoir states $(y)$ at $(q)$ is present.

- **Transfer Learning**

Next, the forecasting model utilizes a TL approach, which transfers LK from a source model $(\vartheta^{sour})$ to the target model $(\vartheta^{tar})$. Also, it improves feature representation quality by utilizing pre-trained knowledge.

$$u^{TL} = (1-\beta)\vartheta^{sour}(q+1) + \beta\vartheta^{tar}(q+1) \tag{36}$$

Here, $(\beta)$ is the transfer coefficient and $(u^{TL})$ specifies the outcome after applying TL.

- **Output Layer**

Finally, the heat stress risk is forecasted in the output layer. This layer maps the high-dimensional outcome of reservoir state to attain the desired output.

$$F = \left\langle \left\{ u^{TL}, \Phi(q+1) \right\} \bullet W_{out} \right\rangle + b^{bias} \tag{37}$$

$$F \rightarrow \begin{cases} \text{Extreme Heat Stress Risk} \\ \text{High Heat Stress Risk} \\ \text{Medium Heat Stress Risk} \\ \text{Low Heat Stress Risk} \end{cases} \tag{38}$$

Where, $(F)$ illustrates the forecasted heat stress risk outcome and $(W_{out}, b^{bias})$ are the output layer’s weight and bias. The pseudocode for EST-SATRON is detailed below,

**Pseudocode for EST-SATRON**

---

**Input:** $(\Xi)$, $(Z)$, $(\Im)$, and $(D) \rightarrow (\Phi)$

**Output:** Forecasted Heat Stress Risk Outcome $(F)$

---

**Begin**

**Initialize** weight, bias, parameters, iteration $(\nu^{itr})$, and maximum iteration $(\nu_{max}^{itr})$

**Set** $(\nu^{itr} = 1)$

**While** $(\nu^{itr} \leq \nu_{max}^{itr})$

**For** each $(\Phi)$ do

**Optimize** reservoir parameters using TSARO

$$R^{score} = \frac{1}{1 + \exp(-\Phi)} \left( \omega^{weight} \bullet Y^{con} + b^{bias} \right)$$

**Obtain** $(\xi_q^{spec})$, $(\lambda_q^{learn})$, and $(I_q^{scale})$

**Update** reservoir state $y(q+1)$

$$y(q+1) = \left(1 - \lambda_q^{learn}\right) y(q) + \lambda_q^{learn} \tanh \left( I_q^{scale} W_{in} \Phi(q+1) + \xi_q^{spec} W_{res} y(q) \right)$$

**Apply** TL

            **Forecast** heat stress risks

        **End** for

    **End** while

    **Return** $(F)$

**End**

---

Therefore, the heat stress risk levels are efficiently forecasted by EST-SATRON.

## 3.11 Explainability

Subsequently, the explainability of $(F)$ is provided using SHADCP to provide transparent heat stress predictions. SHapley Additive exPlanations (SHAP) assign an importance score to each feature for identifying the influence of each feature on forecasting. But, SHAP assumes that input features contribute independently to forecasting that is not true in all cases, thereby misleading interpretations. Thus, Dependency Curvature Function (DCF) is used to measure the dependency/correlation relationship between correlated feature changes. Primarily, the SHAP value $(\phi^g)$ is computed to measure the contribution of feature $(g)$ from $(\Phi)$ for explaining $(F)$.

$$\phi^g = \sum_{X \subseteq X' \setminus \{g\}} \frac{|X|!(X' - |X| - 1)!}{X'} [f(X \,□\, \{g\}) - f(X)] \tag{39}$$

Here, $(X, X')$ indicate the feature subset set of all features in $(\Phi)$, respectively, and $(f)$ denotes the trained EST-SATRON model. Also, the baseline prediction is done for explanation.

Then, DCF is utilized to measure the change in dependency between the correlated features, preventing misleading attribution caused by correlated variables receiving incorrect $\left(\phi^{g}\right)$.

$$\zeta_{gg'} = \left| \frac{\partial^2 d_{gg'}}{\partial t^2} \right| \tag{40}$$

$$\phi_g^{DCF} = \phi_g \left(1 + \alpha \zeta_{gg'}\right) \tag{41}$$

Where, $\left(d_{gg'}\right)$ implies the dependency strength between $(g)$ and another feature $(g')$, $\left(\zeta_{gg'}\right)$ denotes the dependency curvature between $(g)$ and $(g')$, $\left(\frac{\partial^2 d_{gg'}}{\partial t^2}\right)$ represents the second-order change of $\left(d_{gg'}\right)$ over time, and $\left(\phi_g^{DCF}, \alpha\right)$ define the curvature-corrected $\left(\phi^{g}\right)$ and curvature adjustment coefficient, respectively. Thereafter, the feature importance is calculated, and feature ranking is performed. Thus, the proposed SHADCP provides an interpretable explanation by ranking the features according to their DCF-based $\left(\phi_g^{DCF}\right)$ contributions and indicating their positive or negative influence on the forecasted heat stress risk.

## 3.12 Fairness Analysis and Optimization

Lastly, for fairness analysis and optimization of the EST-SATRON model, RSDML is utilized. Reinforcement Learning (RL) enables continuous learning of reservoir configurations to maximize forecasting accuracy, thereby minimizing demographic disparities and making fairness optimization adaptive. But, RL is prone to the exploration-exploitation trade-off in which excessive exploration diminishes performance, while excessive exploitation misses better solutions. Thus, State Diversity Maximization (SDM) is used. This makes the RL strategy visit states significantly different from previously explored states.

**Environment:** Firstly, the environment (EST-SATRON model) is defined to provide the forecasting setting in which the RSDML agent optimizes the EST-SATRON.

**State:** Next, the environment gives the state $\left(S_q^{state}\right)$ at time $(q)$ to the agent to illustrate the current forecasting performance, EST-SATRON configuration, and fairness condition. Here, the forecasting accuracy, F1-score, reservoir size, spectral radius, demographic parity difference, and equal opportunity difference are considered as $\left(S_q^{state}\right)$.

**Action:** Thereafter, the actions $\left(A_q\right)$, such as increase/decrease reservoir size, increase/decrease spectral radius, and increase/decrease fairness regularization weight, are selected using a $\varepsilon-$ greedy policy. This policy balances exploration of novel actions and exploitation of the best-known action. Here, SDM is employed to avoid excessive exploration of already-known states while preventing premature exploitation of suboptimal actions. Consequently, the agent achieves a balanced exploration strategy that accelerates convergence toward optimal policies. Also, the diversity score $\left(\aleph_q\right)$ of $\left(S_q^{state}\right)$ is computed.

$$\aleph_q = \min_{S_{q'''}^{state} \in S_{visited}} \left\| S_q^{state} - S_{q'''}^{state} \right\|_2 \tag{42}$$

$$\varepsilon_q = \frac{\aleph_q}{\aleph_q + \chi} \tag{43}$$

$$A_q = \begin{cases} \text{random action,} & \text{with probability } \varepsilon_q \\ \underset{A}{\arg\max}\, Q\left(S_q^{state}, A\right), & \text{with probability } 1-\varepsilon_q \end{cases} \tag{44}$$

Here, $\left(S_{visited}\right)$ is the previously visited states $\left(S_{q'''}^{state}\right)$, $\left(\varepsilon_q, \chi\right)$ signify the exploration probability and exploration control parameter, respectively, and $Q\left(S_q^{state}, A\right)$ symbolizes the Q-value of action $\left(A\right)$ in $\left(S_q^{state}\right)$.

**Reward:** After action selection, the RSDML agent executes the selected $\left(A_q\right)$ by updating EST-SATRON parameters. Subsequently, the reward $\left(\Re_q\right)$, which maximizes forecasting performance and fairness, is calculated, and the next state $\left(S_{q+1}^{state}\right)$ is obtained.

**Learning:** Finally, the RSDML agent utilizes $\left(S_{q+1}^{state}\right)$ and $\left(\Re_q\right)$ to update its knowledge, obtaining the updated Q-value.

$$Q\left(S_q^{state}, A_q\right) \leftarrow Q\left(S_q^{state}, A_q\right) + \eta\left[\Re_q + \gamma \max_{A} Q\left(S_{q+1}^{state}, A\right) - Q\left(S_q^{state}, A_q\right)\right] \tag{45}$$

Where, $\left(\eta, \gamma\right)$ denote the learning rate and discount factor, respectively. The process is repeated until convergence is met. Hence, the proposed RSDML efficiently optimizes the EST-SATRON by balancing predictive performance and fairness across demographic groups. The pseudocode for the proposed RSDML is given as follows,

**Pseudocode for RSDML**

---

**Input:** EST-SATRON model with its parameters

**Output:** Fairness-optimized EST-SATRON

---

**Begin**

**Initialize** environment, $\left(S_q^{state}, A_q\right)$, $(\eta, \gamma)$, iteration $\left(\nu^{itr}\right)$, and maximum iteration $\left(\nu_{max}^{itr}\right)$

**Set** $\left(\nu^{itr} = 1\right)$

**While** $\left(\nu^{itr} \leq \nu_{max}^{itr}\right)$

**For** each EST-SATRON’s parameters do

**Define** environment and state

**Select** action $\left(A_q\right)$

**Compute** diversity score $\left(\aleph_q\right)$ #SDM

$$\aleph_q = \min_{S_{q'''}^{state} \in S_{visited}} \left\| S_q^{state} - S_{q'''}^{state} \right\|_2$$

**Attain** $\left(\varepsilon_q\right)$ and $A_q = \begin{cases} \text{random action,} & \text{with probability } \varepsilon_q \\ \arg\max\limits_{A} Q\left(S_{q'''}^{state}, A\right), & \text{with probability } 1 - \varepsilon_q \end{cases}$

**Obtain** rewards

**Update** Q-value

$$Q\left(S_q^{state}, A_q\right) \leftarrow Q\left(S_q^{state}, A_q\right) + \eta \left[ \Re_q + \gamma \max_{A} Q\left(S_{q+1}^{state}, A\right) - Q\left(S_q^{state}, A_q\right) \right]$$

**End** for

**End** while

**Return** optimized EST-SATRON

**End**

---

Thus, HS data are wielded for training the proposed HSRF model. Further, the proposed HSRF model’s performance is externally validated using essential information from three unseen external databases: the National Health and Nutrition Examination Survey (NHANES), the OpenAQ platform, and National Oceanic and Atmospheric Administration (NOAA) climate data. Cross-validation is performed to assess the model’s robustness and generalization capability. Hence, the proposed model effectively forecasts heat-stress risk while supporting fairness analysis and optimization through external validation.

# 4. RESULTS AND DISCUSSION

Here, the proposed HSRF framework’s significance and efficiency are validated through empirical assessment and numerical validation. The performance of the proposed modules is validated with respect to statistical significance, reliability characteristics, and cross-fold validation, revealing the model’s superiority. Further, the implementation of the proposed work is done on the working platform of PYTHON.

## 4.1 Dataset description

The proposed heat stroke prediction framework is trained on the publicly available dataset named the Heat Stroke (HS) dataset. The HS dataset provides detailed insight into heat-stroke-related conditions and associated physiological/environmental characteristics, making it well-suited for accurate HS forecasting. Totally, the HS dataset includes 580 numbers of data. From the total data, 80% and 20% data are allocated for training (464 data) as well as testing (116 data), respectively.

**External validation:** In the same manner, the proposed work’s performance is tested by combining the essential information from three external unseen databases, namely the NHANES, OpenAQ platform, and NOAA climate data. NHANES provides demographic, health, and laboratory information for adults and children, thus aiding in identifying individual susceptibility to heat exposure. OpenAQ platform involves real-time and historical ground-level air quality measurements, thereby providing environmental variables relevant to heat-stress risk assessment. Further, NOAA climate data is a public repository of historical weather and climate observations, offering temperature, wind, and other meteorological measurements at different temporal scales. The above-mentioned datasets provide demographic, air-quality, and meteorological information for testing the proposed heat stroke forecasting model on data from populations not considered during model training. Overall, the external validation set includes a total of 961 data.

**Table 1:** Training and validation samples

| **HS dataset (training dataset)** | | |
| --- | --- | --- |
| **Training (80%)** | 464 | **Publicly accessible link:** **https://www.kaggle.com/datasets/tahiatazin1510997643/heat-stroke** |
| **Testing (20%)** | 116 | |
| **Total** | 580 | |
| **External validation dataset** | | |

| **Publicly accessible links** | | **Total samples** |
| --- | --- | --- |
| **NHANES** | **https://www.kaggle.com/datasets/cdc/national-health-and-nutrition-examination-survey** | 961 |
| **OpenAQ** | **https://openaq.org/** | |
| **NOAA climate data** | **https://www.ncei.noaa.gov/cdo-web/** | |

Table 1 showcases the characteristics of the training dataset and validation sample set.

## 4.2 Experimental assessment for heat stroke prediction framework

This section aims to showcase the numerical results of the proposed heat stroke prediction framework regarding the training dataset (HS dataset).

### 4.2.1 Performance validation regarding several quality factors

Here, the performance of the proposed modules, such as fairness analysis and optimization, heatstroke forecasting, explainability, feature interaction graph construction, and hidden dynamic analysis, is validated regarding several result metrics.

**Empirical assessment for fairness analysis and optimization –** To illustrate the efficiency of the proposed RSDML in fairness analysis and optimization, performance validation is carried out.

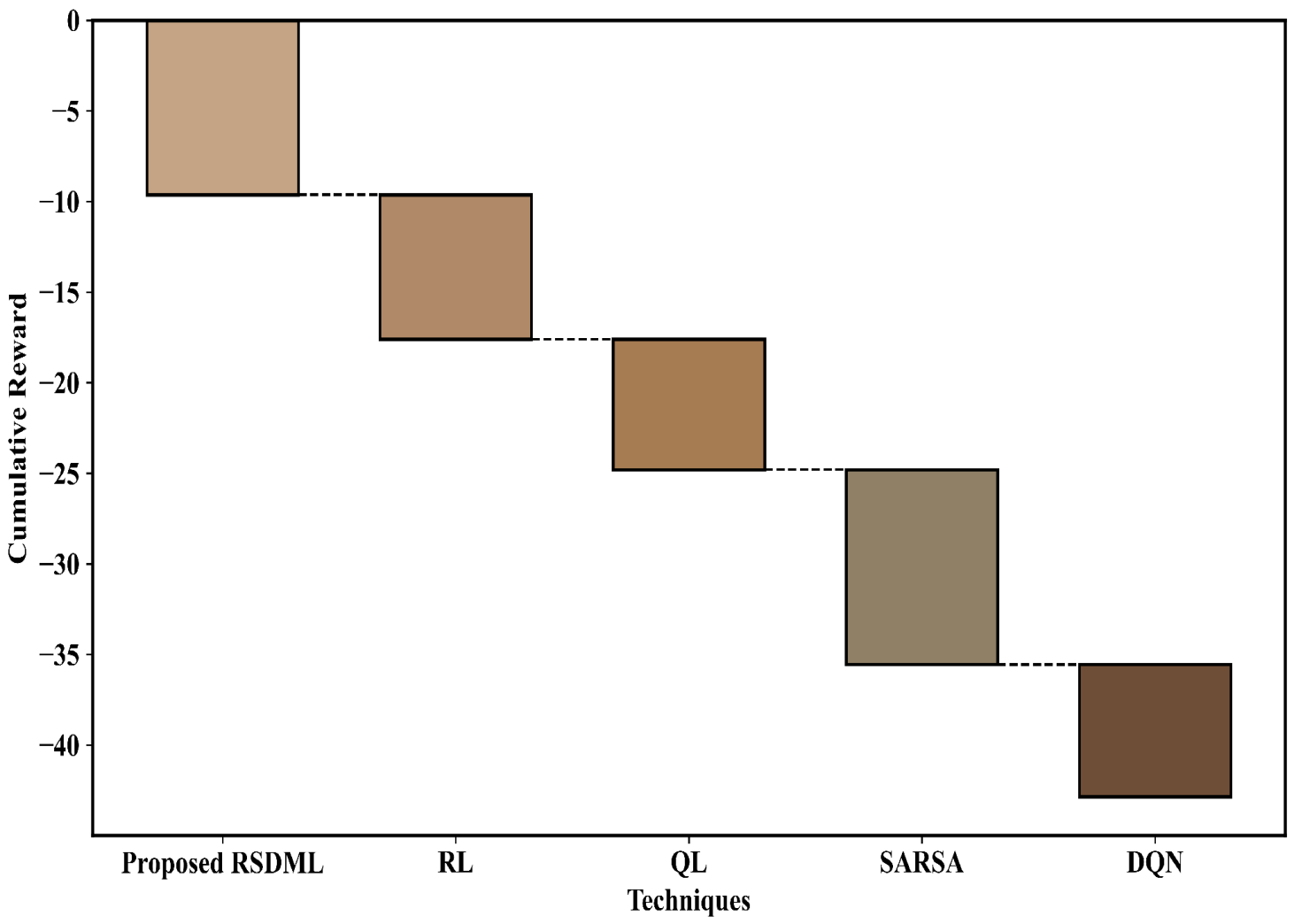

Cumulative Reward
0
−5
−10
−15
−20
−25
−30
−35
−40
Proposed RSDML
RL
QL
SARSA
DQN
Techniques

**(a)**

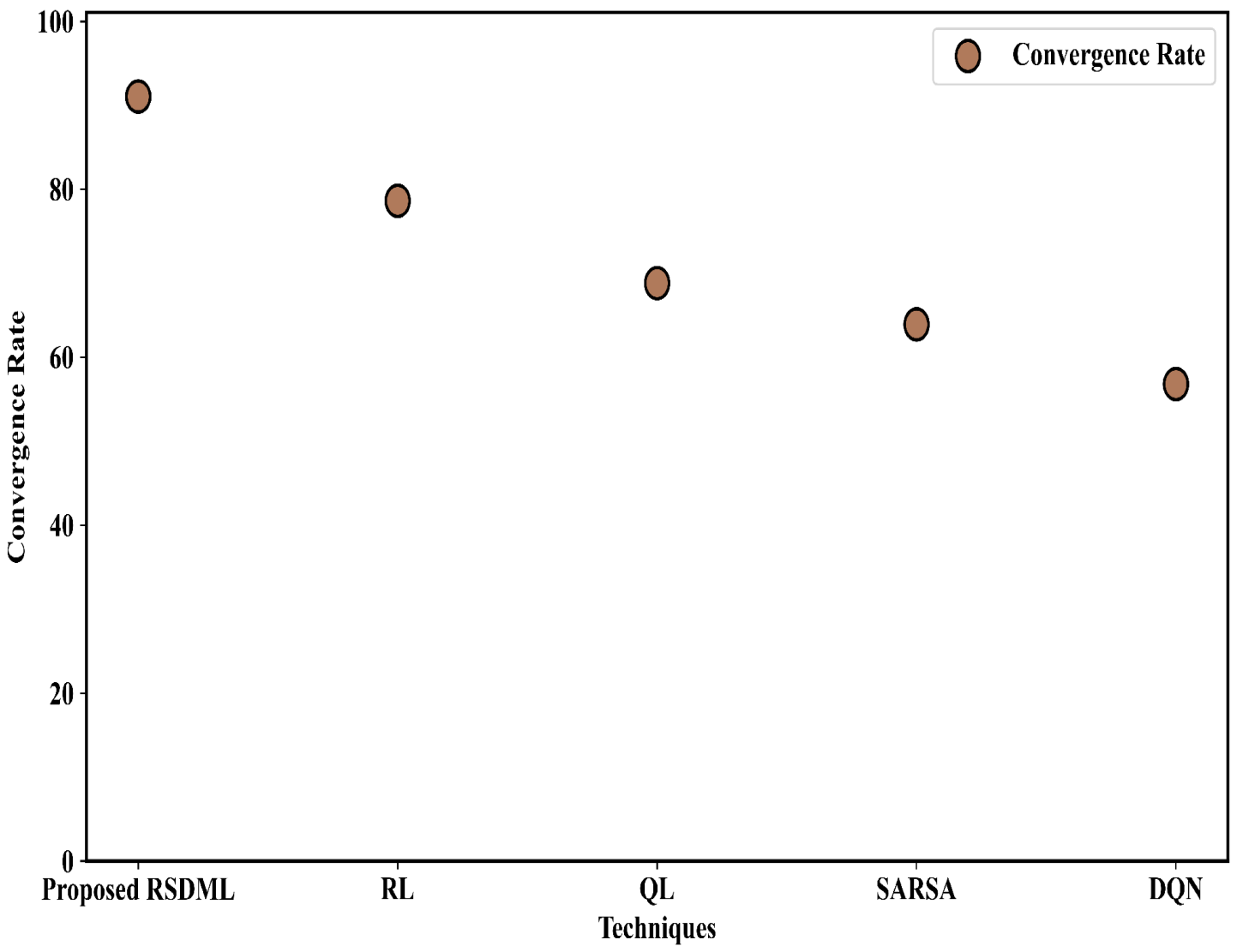

Convergence Rate
100
80
60
40
20
0
Convergence Rate
Proposed RSDML
RL
QL
SARSA
DQN
Techniques

**(b)**

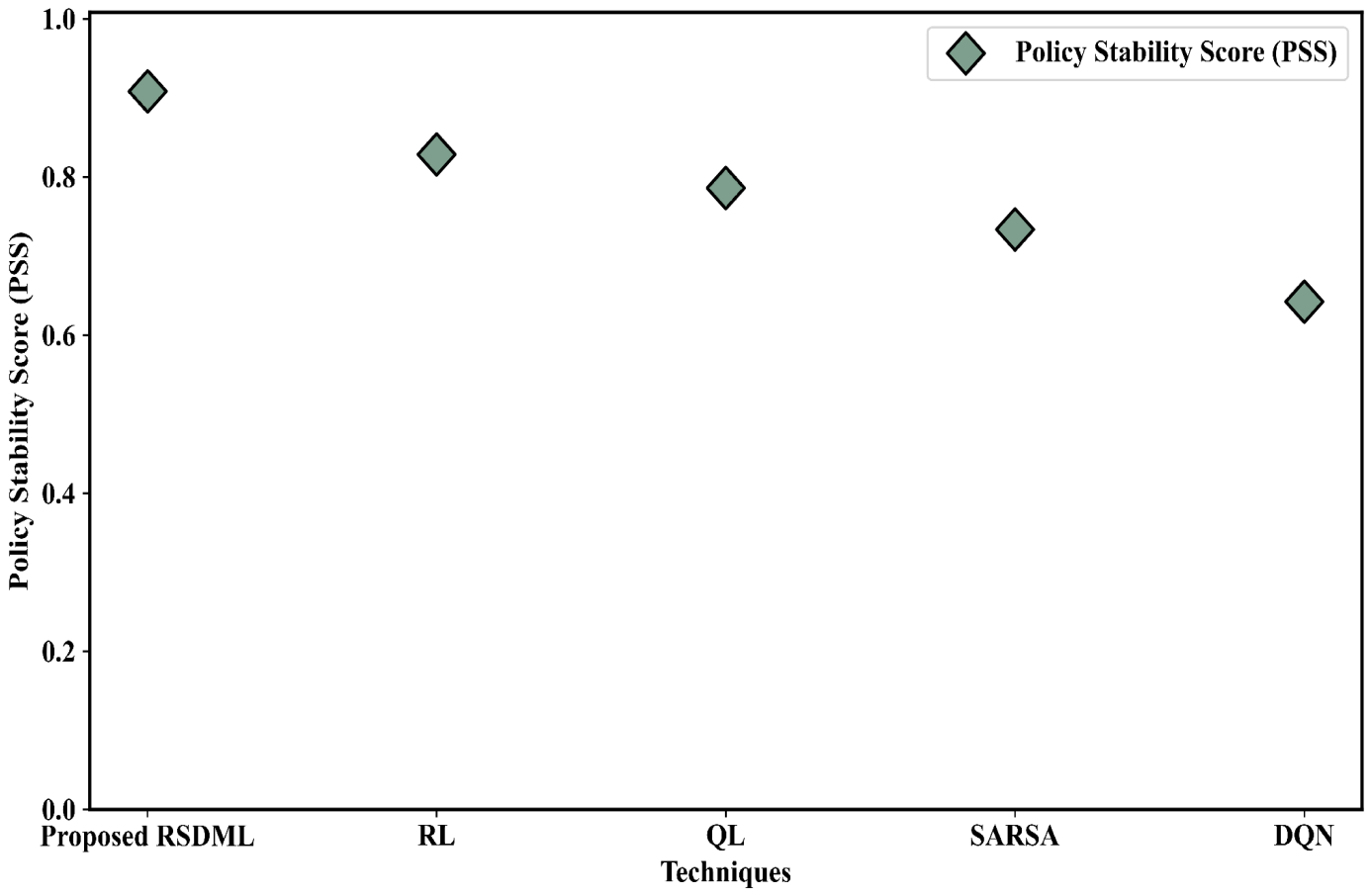

**(c)**

**Figure 3:** Performance analysis of the proposed RSDML and existing algorithms based on (a) cumulative reward, (b) convergence rate, and (c) policy stability score

In Figures 3 (a), (b), and (c), the proposed RSDML’s performance is weighed against the existing approaches, such as RL, Q-Learning (QL), State-Action-Reward-State-Action (SARSA), together with Deep Q-Network (DQN), with respect to the cumulative reward, convergence rate, and policy stability score. The proposed RSDML relied on SDM to prioritize genuinely unique regions of the state space and avoid excessive exploration of already-known states, thus minimizing premature exploitation. Therefore, the proposed RSDML obtained maximum cumulative reward (-9.63600), convergence rate (91.06), and policy stability score (0.9087). Yet, the RL had a trade-off issue between exploration and exploitation, reducing the tuning performance. Here, the RL obtained a cumulative reward, convergence rate, and policy stability score of -17.6000, 78.76, and 0.82854, correspondingly. Also, SARSA had suboptimal performance owing to hyperparameter sensitivity. Hence, the analysis outcomes proved the reliability of the proposed approach in fairness analysis and optimization.

**Numerical investigation for heatstroke forecasting -** For heatstroke forecasting, the proposed EST-SATRON’s performance is compared with several existing classifiers, such as ESN, Gated Recurrent Unit (GRU), Bidirectional Long Short-Term Memory (Bi-LSTM), together with Long Short-Term Memory (LSTM). Moreover, the quantitative factors, such as Equal Opportunity Difference (EOD), Equalized Odds Difference (EODD), Disparate Impact Ratio (DIR), Heat Risk Sensitivity Gap (HRSG), Root Mean Square Error (RMSE), Mean Absolute Error (MAE), and Mean Squared Error (MSE), are considered to perform an empirical assessment. Here, the final heat stroke forecasting results are provided by averaging the numerical values obtained from the five validation runs.

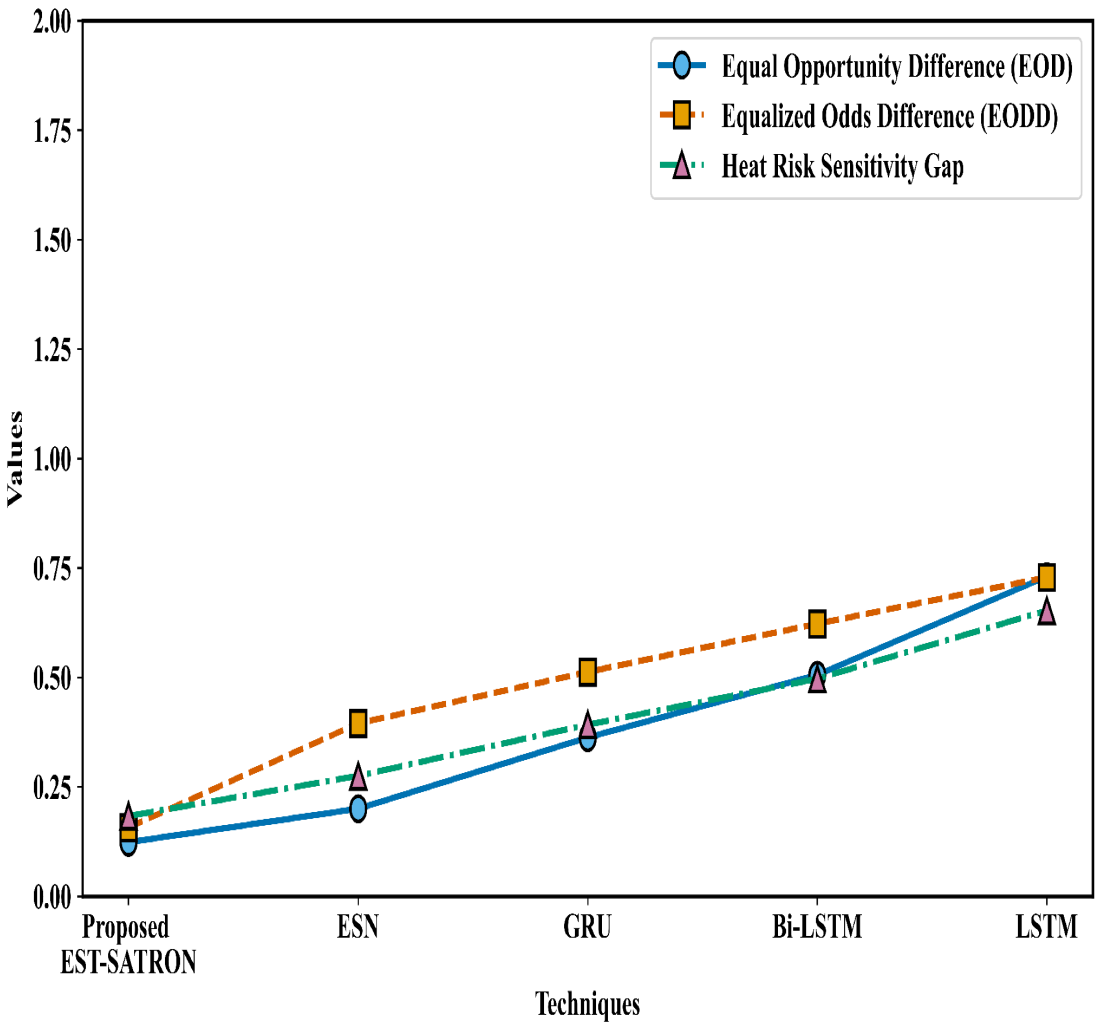

**(a)**

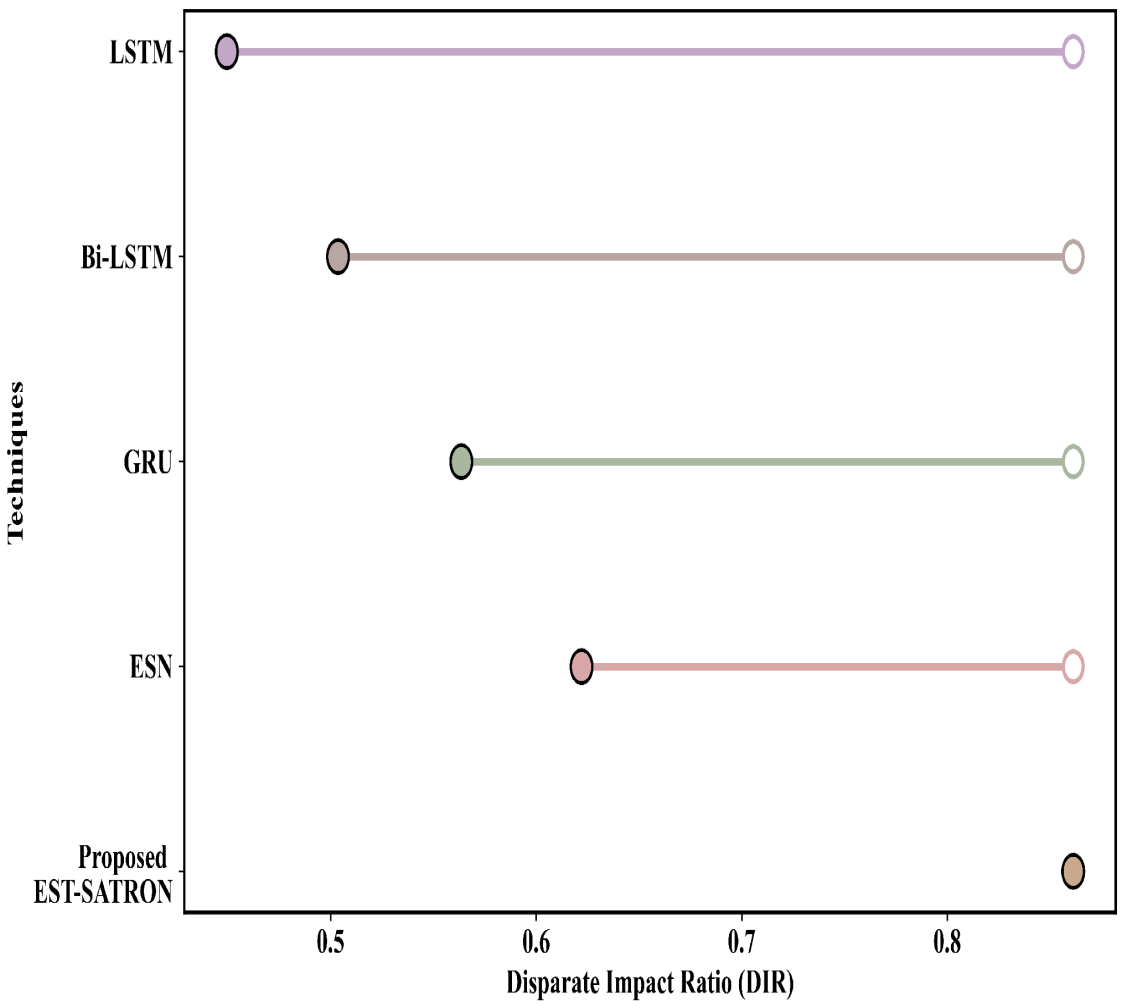

**(b)**

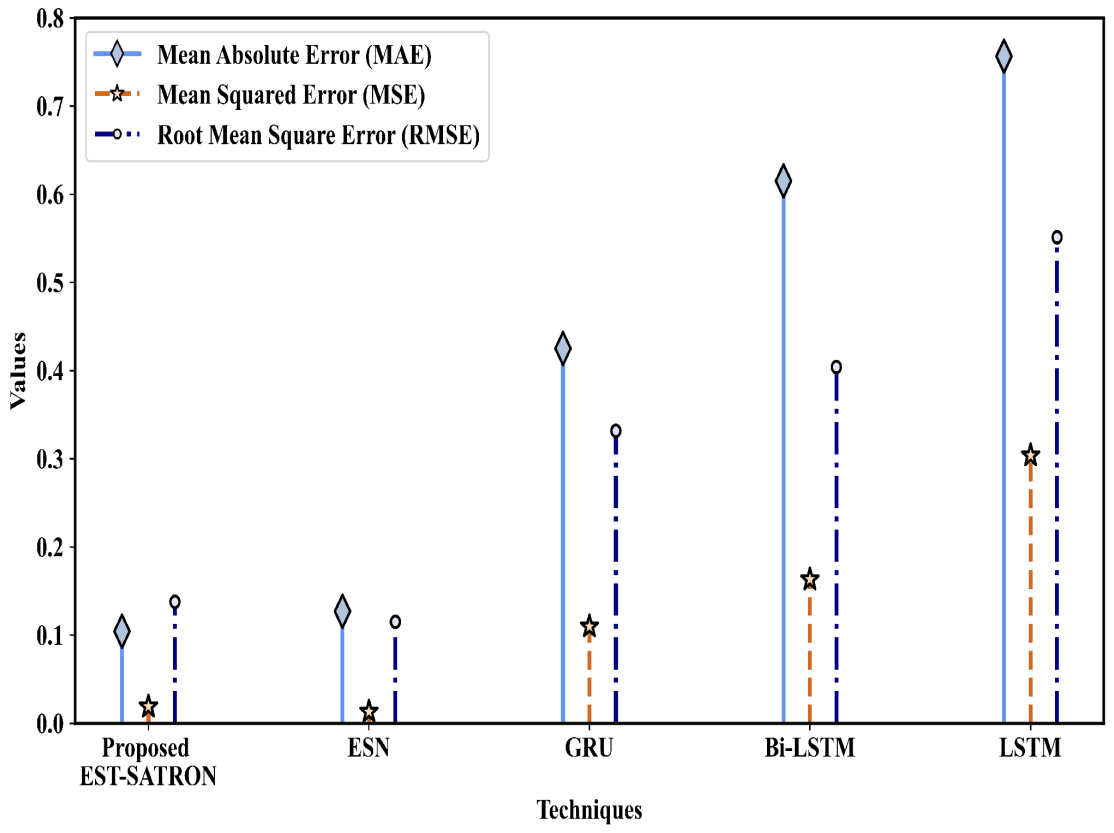

**(c)**

**Figure 4:** Experimental validation for HS forecasting regarding (a) EOD, EODD, and HRSG, (b) DIR, and (c) RMSE, MAE, and MSE

As per Figure 4, the proposed EST-SATRON obtained better outcomes when compared to the existing classifiers. Here, the proposed EST-SATRON achieved impressive forecasting results due to the inclusion of TSARO that continuously adjusted reservoir memory, forgetting behavior, and input excitation. Owing to the inappropriate parameter settings, the traditional ESN had poor forecasting outcomes. Thus, the proposed EST-SATRON achieved EOD, EODD, HRSG, DIR, RMSE, MAE, and MSE of 0.12342, 0.15678, 0.86123, 0.18325, 0.14515, 0.10661, and 0.02107, respectively. But, the EOD, EODD, HRSG, DIR, RMSE, MAE, and MSE attained by the LSTM were 0.72447, 0.72330, 0.45493, 0.64880, 0.55219, 0.75721, and 0.30492, respectively. The absence of effective weight configuration in the existing LSTM led to poor forecasting performance. Therefore, the prominence of the proposed approach was evidenced.

**Trustworthiness validation for explainability –** To ensure the model’s transparency, a numerical investigation of the proposed SHADCP and existing techniques, such as SHAP, Local Interpretable Model-agnostic Explanations (LIME), Permutation Feature Importance (PFI), and Shapley Additive Global Explanations (SAGE), is carried out.

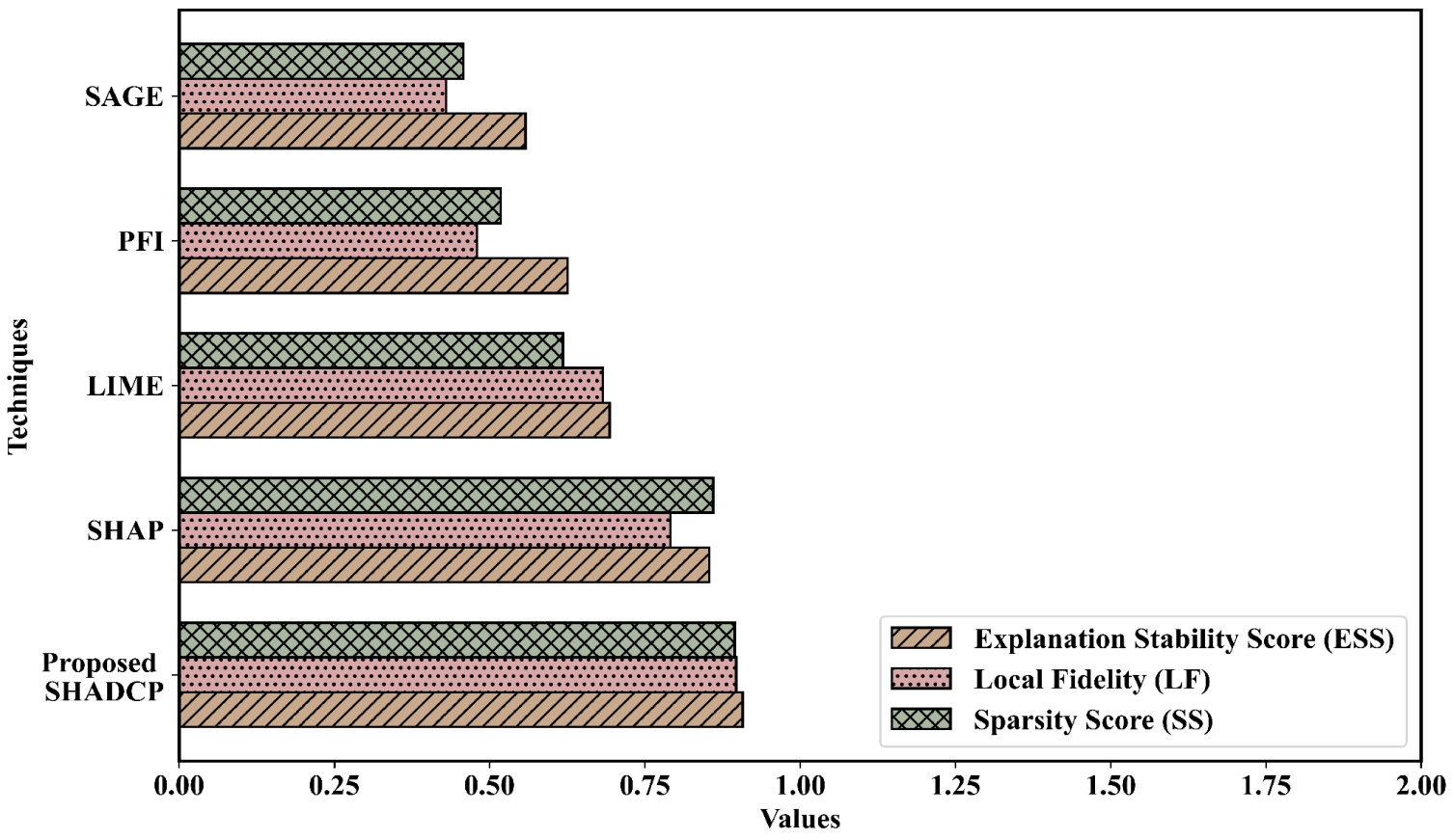

**Figure 5:** Graphical representation of the trustworthiness analysis

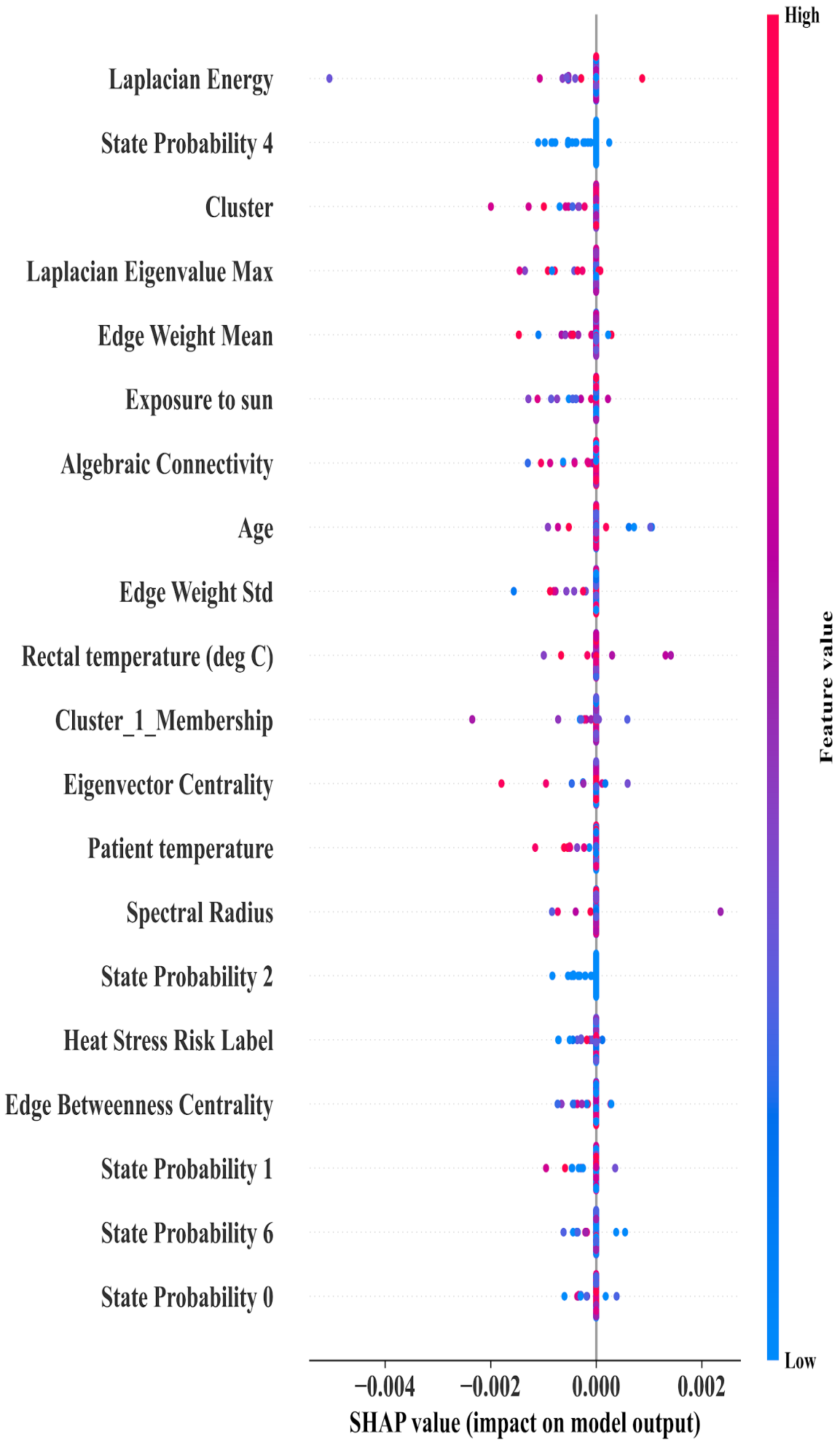

**Figure 6:** Feature interpretation assessment

In Figures 5 and 6, the feature importance visualization outcomes of the proposed SHADCP and traditional techniques is depicted. In the proposed SHADCP, the presence of DCF effectively measures the dependency relationship between correlated feature changes, thus aiding in preventing misleading attribution. Therefore, the proposed SHADCP attained maximum Explanation Stability Score (ESS) (0.907), Local Fidelity (LF) (0.896), and Sparsity Score (SS) (0.895). Nevertheless, the conventional LIME obtained ESS, LF, and SS of 0.693, 0.682, and 0.618, respectively. Owing to the improper feature weight assignment, the LIME had suboptimal interpretation results. Further, the proposed SHADCP provided trustworthy HS forecasting by identifying the relative contribution of demographic, environmental, and graph-derived features. Here, the feature importance analysis showcased that Laplacian energy, state probability 4, cluster, and Laplacian eigenvalue max were the most influential features regarding heat stress risk predictions. The consistent interpretation improved model transparency.

**Experimental evaluation for feature interaction graph construction** – In the same manner, the experimental assessment is done for feature interaction graph construction with respect to the Graph Density (GD), Average Node Degree (AND), and Feature Interaction Strength (FIS).

**Table 2:** Performance analysis of the proposed OILGAT and traditional algorithms

| Metrics | Proposed OILGAT | GAT | GCN | GraphSAGE | GTN |
| --- | --- | --- | --- | --- | --- |
| GD | 0.92841 | 0.84747 | 0.76938 | 0.69400 | 0.61870 |
| AND | 28.0999 | 24.8998 | 22.1999 | 18.8975 | 15.29741 |
| FIS | 0.92056 | 0.85523 | 0.77012 | 0.67405 | 0.58256 |

In Table 2, the experimental analysis for feature interaction graph construction is illustrated. Here, the performance of the existing techniques, such as GAT, Graph Convolutional Network (GCN), Graph Sample and Aggregate (GraphSAGE), and Graph Transformer Network (GTN), is compared with the proposed OILGAT. The proposed OILGAT adopted OIL to learn different interaction patterns instead of repeatedly considering similar neighborhood information, thereby obtaining impressive performance. Accordingly, the proposed OILGAT obtained GD, AND, and FIS of 0.92841, 28.0999, and 0.92056, respectively. But, the conventional algorithms had limited performance in feature interaction graph construction. As the GTN was more sensitive to noise and spurious connections, it obtained poor performance. Therefore, the proposed method had higher superiority than existing approaches.

**Performance validation for hidden dynamic analysis –** In order to illustrate the model’s reliability in hidden dynamic analysis, experimental validation is carried out.

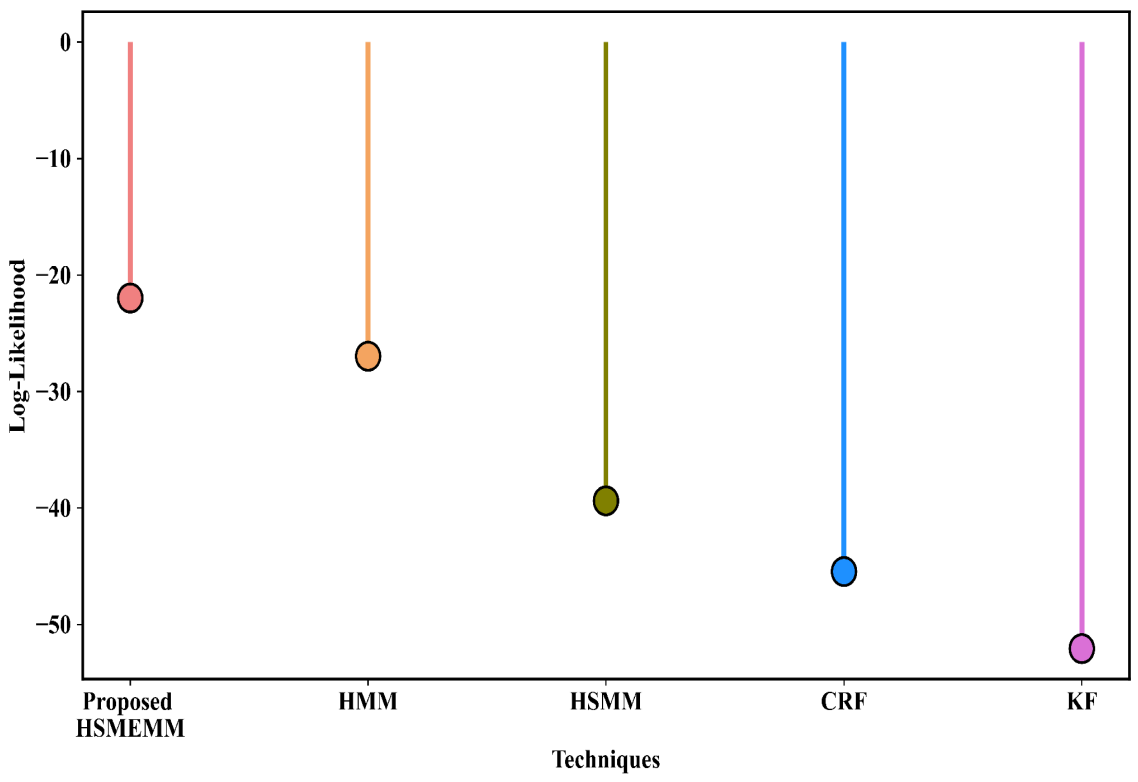

**(a)**

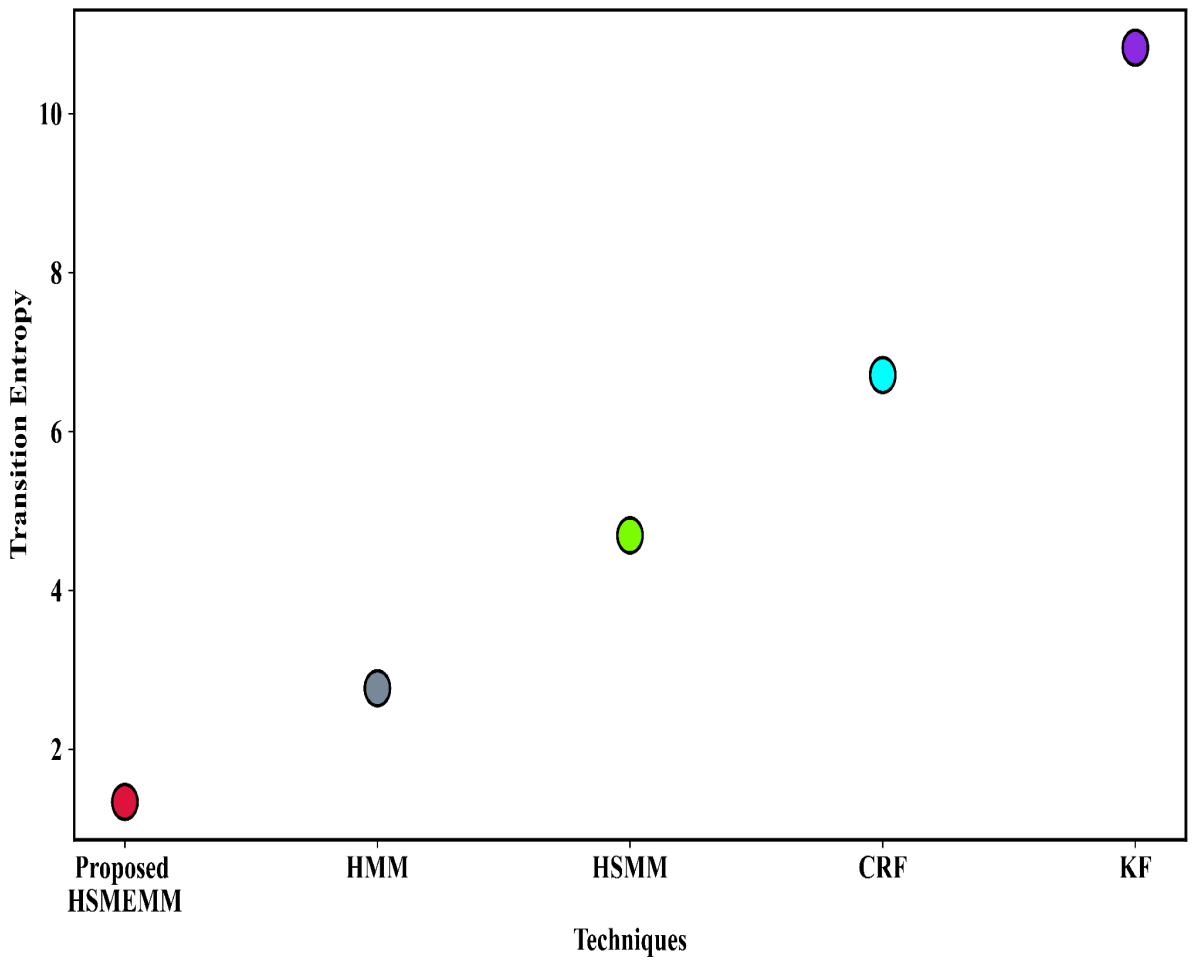

**(b)**

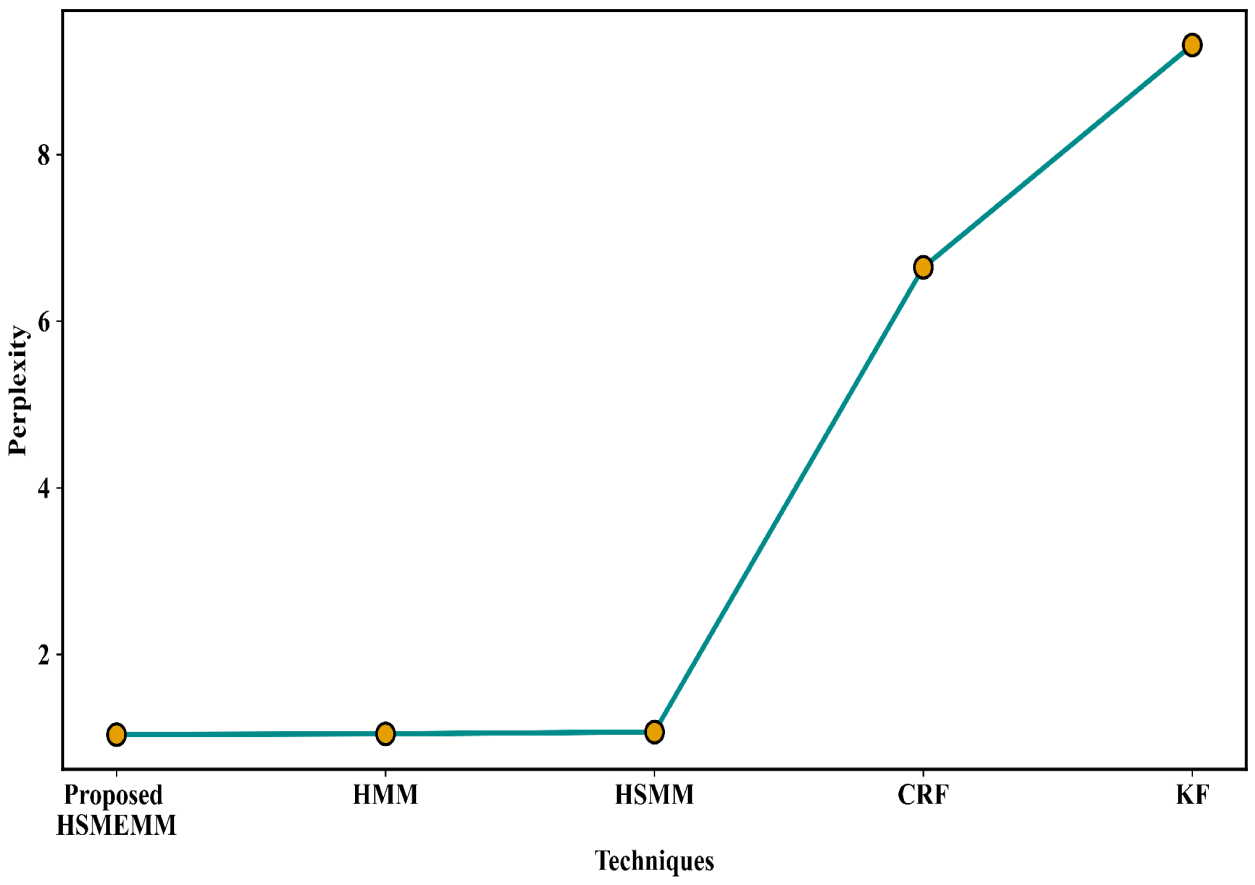

**(c)**

**Figure 7:** Empirical analysis for hidden dynamic analysis with respect to (a) log-likelihood, (b) transition entropy, and (c) perplexity

In Figure 7, the log-likelihood, transition entropy, and perplexity of the proposed HSMEMM and traditional algorithms like HMM, Hidden Semi-Markov Model (HSMM), Conditional Random Field (CRF), and Kalman Filter (KF), are evaluated. By accurately capturing the complex nonlinear evolution patterns using SME, the proposed HSMEMM obtained better state estimation performance. Here, the proposed HSMEMM attained log-likelihood, transition entropy, and perplexity of -21.98, 1.49911, and 0.920561, respectively. Nevertheless, the traditional CRF achieved log-likelihood, transition entropy, and perplexity of -45.45, 6.86964, and 6.64565, respectively. Owing to the improper transition weight configuration, the existing CRF had biased estimation results. Thus, the numerical results showed that the proposed method was more effective than prevailing approaches.

### 4.2.2 Stratified K-fold Validation

To ensure reliable and unbiased evaluation while preserving the original class distribution, stratified 5-fold cross-validation is carried out. Here, the dataset is divided into five approximately equal folds. Each fold contains nearly 20% of the samples. Across five iterations, four folds (80%) are wielded for training, and the remaining fold (20%) is used for validation, ensuring that each fold serves as the validation set exactly once. Thus, the stratified cross-fold validation provides a more reliable assessment of model generalization.

**Table 3:** Stratified cross-fold validation results regarding (a) Proposed EST-SATRON, (b) ESN, (c) GRU, (d) Bi-LSTM, and (e) LSTM

**(a)**

| **Proposed EST-SATRON** | | | | |
| --- | --- | --- | --- | --- |
| **Fold** | **MSE** | **RMSE** | **MAE** | **R2** |
| 1 | 0.13257 | 0.19842 | 0.33060 | 0.95846 |
| 2 | 0.13264 | 0.21204 | 0.33079 | 0.96061 |
| 3 | 0.13249 | 0.18217 | 0.33028 | 0.96048 |
| 4 | 0.13243 | 0.16944 | 0.33007 | 0.96190 |
| 5 | 0.13253 | 0.19008 | 0.33040 | 0.96095 |
| Mean | 0.13253 | 0.19043 | 0.33043 | 0.96048 |
| Std | 0.00008 | 0.01612 | 0.00027 | 0.00125 |
| Independent Test | 0.13230 | 0.1378 | 0.32957 | 0.96110 |

**(b)**

| **ESN** | | | | |
|---|---|---|---|---|
| **Fold** | **MSE** | **RMSE** | **MAE** | **R2** |
| 1 | 0.21714 | 0.12671 | 0.45267 | 0.90703 |
| 2 | 0.21724 | 0.15514 | 0.45297 | 0.90639 |
| 3 | 0.21721 | 0.14668 | 0.45313 | 0.90516 |
| 4 | 0.21709 | 0.10899 | 0.45250 | 0.90804 |
| 5 | 0.21712 | 0.11891 | 0.45261 | 0.90799 |
| Mean | 0.21716 | 0.13129 | 0.45277 | 0.90692 |
| Std | 0.00006 | 0.01921 | 0.00026 | 0.00120 |
| Independent Test | 0.21711 | 0.11506 | 0.45248 | 0.90496 |

**(c)**

| **GRU** | | | | |
| --- | --- | --- | --- | --- |
| **Fold** | **MSE** | **RMSE** | **MAE** | **R2** |
| 1 | 0.30529 | 0.13599 | 0.53183 | 0.84826 |
| 2 | 0.30532 | 0.14744 | 0.53182 | 0.84767 |
| 3 | 0.30529 | 0.13608 | 0.53187 | 0.84779 |
| 4 | 0.30526 | 0.12678 | 0.53176 | 0.84919 |
| 5 | 0.30534 | 0.15204 | 0.53187 | 0.84768 |
| Mean | 0.30530 | 0.13967 | 0.53183 | 0.84812 |
| Std | 0.00002 | 0.01007 | 0.00004 | 0.00064 |
| Independent Test | 0.11216 | 0.33491 | 0.42509 | -0.13885 |

**(d)**

| **Bi-LSTM** | | | | |
| --- | --- | --- | --- | --- |
| **Fold** | **MSE** | **RMSE** | **MAE** | **R2** |
| 1 | 0.37970 | 0.12549 | 0.60401 | 0.79069 |
| 2 | 0.37978 | 0.15314 | 0.60410 | 0.78977 |
| 3 | 0.37971 | 0.12805 | 0.60408 | 0.79014 |
| 4 | 0.37965 | 0.10418 | 0.60390 | 0.79262 |
| 5 | 0.37970 | 0.12325 | 0.60401 | 0.79157 |
| Mean | 0.37971 | 0.12682 | 0.60402 | 0.79096 |
| Std | 0.00004 | 0.01747 | 0.00008 | 0.00115 |
| Independent Test | 0.37974 | 0.14052 | 0.60411 | 0.78984 |

**(e)**

| **LSTM** | | | | |
|---|---|---|---|---|
| **Fold** | **MSE** | **RMSE** | **MAE** | **R2** |
| 1 | 0.44441 | 0.12215 | 0.68796 | 0.72381 |
| 2 | 0.44450 | 0.15130 | 0.68809 | 0.72259 |
| 3 | 0.44440 | 0.11658 | 0.68797 | 0.72430 |
| 4 | 0.44437 | 0.10330 | 0.68786 | 0.72558 |
| 5 | 0.44440 | 0.11752 | 0.68792 | 0.72499 |
| Mean | 0.44442 | 0.12217 | 0.68796 | 0.72426 |
| Std | 0.00005 | 0.01772 | 0.00008 | 0.00114 |
| Independent Test | 0.44446 | 0.13830 | 0.68808 | 0.72274 |

Tables 3 (a) to (e) showcase the stratified cross-fold validation results with mean (average performance across the five folds), standard deviation (variation in performance across the folds), and independent tests for the proposed EST-SATRON and existing ESN, GRU, Bi-LSTM, and LSTM. At fold 1, the proposed EST-SATRON achieved MSE, RMSE, MAE, and $R^2$ of 0.1325, 0.1984, 0.3306, and 0.9584, respectively, showcasing strong forecasting performance. Also, the proposed EST-SATRON obtained a mean MSE of 0.13254, RMSE of 0.19043, MAE of 0.3304, and $R^2$ of 0.96048, respectively. The narrow variation across folds indicated a low standard deviation, confirming that the proposed EST-SATRON maintained stable and consistent forecasting performance across different validation subsets. Also, the independent test achieved an $R^2$ of 0.96110, supporting its generalization capability. In the same manner, the traditional ESN achieved an MSE of 0.21722, RMSE of 0.14669, MAE of 0.45313, and $R^2$ of 0.90516 at fold 3, representing stable predictive capability. However, the existing ESN obtained mean values of MSE, RMSE, MAE, and $R^2$ of 0.21717, 0.13129, 0.45278, and 0.90693, respectively. Compared with the proposed EST-SATRON, the conventional ESN showcased higher prediction errors and lower $R^2$, indicating weaker generalization capability. Due to its limited ability to model complex feature interactions, the existing ESN had poor effectiveness. On the other hand, the traditional LSTM achieved a mean MSE of 0.4442, MAE of 0.68796, and $R^2$ of 0.72426, showcasing moderate predictive capability. But, the higher standard deviations demonstrated poor stability. Thus, the inclusion of transfer learning aided in improving the model’s adaptability and learning ability in handling unseen sample sets. Overall, the stratified cross-fold validation outcomes revealed the proposed work’s effectiveness and reliability in heat stroke forecasting.

### 4.2.3 Statistical significance and reliability analysis

Similarly, statistical significance analysis is done to determine whether the performance differences between models are statistically significant rather than caused by random variation. Here, the statistical significance of the proposed work is validated according to the p-value analysis, confidence interval, Brier score, and stability assessment.

(a) **p-value assessment**

The p-value analysis measures whether the observed performance difference between the proposed model and comparison models is statistically meaningful. Generally, p-value $< 0.05$ indicates a better performance.

**Table 4:** Statistical significance analysis of the proposed EST-SATRON and existing models

| Proposed model | Comparison models | P-value |
| --- | --- | --- |
| Proposed EST-SATRON | Proposed | 0.00000000000000000000898512 |
| Proposed EST-SATRON | ESN | 0.000000000000528 |
| Proposed EST-SATRON | GRU | 0.000000000000000238 |
| Proposed EST-SATRON | Bi-LSTM | 0.0000000000000000346 |
| Proposed EST-SATRON | LSTM | 0.000000000000000591 |

The p-value analysis of the proposed EST-SATRON and existing models with respect to the Wilcoxon signed-rank test is showcased in Table 4. The Wilcoxon signed-rank test is a non-parametric statistical test utilized to compare the paired performance results of two models. Then, it determines whether their performance difference is statistically significant using the p-value. Here, the proposed EST-SATRON obtained an extremely small p-value of 0.00000000000000000000898512, whereas the existing ESN attained a p-value of 0.000000000000528. The proposed EST-SATRON achieved lower prediction errors and higher predictive performance due to its complex feature interaction modeling and dynamic heat-stress pattern analysis. Thus, the results provided strong statistical evidence that the performance improvement of EST-SATRON was statistically significant.

### (b) **Confidence interval analysis**

Additionally, 95% Confidence Interval (CI) analysis is done to validate the model’s superiority. A 95% CI provides a range of values within which the model’s performance is expected to fall with 95% confidence. Basically, a narrower CI showcases more precise performance predictions, while a wider CI indicates greater variability.

**Table 5:** Confidence interval analysis for HS forecasting

| Algorithms | Metrics | Values | CI-Lower | CI-Upper |
| --- | --- | --- | --- | --- |
| Proposed EST-SATRON | MAE | 0.031282 | 0.02639 | 0.036722 |
| Proposed EST-SATRON | MSE | 0.001723 | 0.001146 | 0.002493 |
| Proposed EST-SATRON | RMSE | 0.041294 | 0.033849 | 0.049933 |
| Proposed EST-SATRON | $R^2$ | 0.81912 | 0.770976 | 0.854348 |
| ESN | MAE | 0.084237 | 0.071195 | 0.09875 |
| ESN | MSE | 0.013268 | 0.008921 | 0.018704 |
| ESN | RMSE | 0.114648 | 0.094451 | 0.136762 |
| ESN | $R^2$ | -0.39453 | -0.69987 | -0.16149 |
| GRU | MAE | 0.087141 | 0.073529 | 0.101209 |
| GRU | MSE | 0.013455 | 0.008724 | 0.018835 |
| GRU | RMSE | 0.11547 | 0.093403 | 0.13724 |
| GRU | $R^2$ | -0.42241 | -0.7487 | -0.18787 |
| Bi-LSTM | MAE | 0.104406 | 0.08912 | 0.120969 |
| Bi-LSTM | MSE | 0.017935 | 0.012438 | 0.024227 |
| Bi-LSTM | RMSE | 0.133446 | 0.111525 | 0.155649 |
| Bi-LSTM | $R^2$ | -0.88713 | -1.38139 | -0.50494 |
| LSTM | MAE | 0.090748 | 0.077286 | 0.106006 |
| LSTM | MSE | 0.014225 | 0.010071 | 0.019849 |
| LSTM | RMSE | 0.118813 | 0.100353 | 0.140886 |
| LSTM | $R^2$ | -0.50113 | -0.83434 | -0.26384 |

Table 5 showcases the 95% confidence interval analysis of the proposed EST-SATRON and other existing classifiers. The confidence intervals for the proposed EST-SATRON were (0.02639, 0.03672) for MAE, (0.00115, 0.00249) for MSE, (0.03385, 0.04993) for RMSE, and (0.77098, 0.85435) for $R^2$. The existing LSTM obtained confidence intervals of (0.090748, 0.077286), (0.014225, 0.010071), (0.118813, 0.100353), and (-0.50113, -0.83434) for MAE, MSE, RMSE, and $R^2$, respectively. However, the existing LSTM exhibited substantially higher error intervals. Overall, the proposed EST-SATRON achieved lower prediction errors in heat stroke prediction than the comparison models. Therefore, the proposed model had stable performance within a well-defined statistical range.

### (c) **Brier score validation**

Here, Brier score validation is done to measure the calibration of probabilistic predictions by calculating the mean squared difference betwixt the predicted probability and the actual outcome. Essentially, lower Brier scores indicate better-calibrated and more reliable predictions.

**Table 6:** Brier score validation for HS forecasting

| Algorithms | Brier Score | Mean Confidence | Calibration Error |
| --- | --- | --- | --- |
| Proposed EST-SATRON | 0.19740596 | 0.385546602 | 0.114453 |
| ESN | 0.216296214 | 0.459146804 | 0.040853 |
| GRU | 0.237198105 | 0.362928576 | 0.137071 |
| Bi-LSTM | 0.253640749 | 0.302300007 | 0.1977 |
| LSTM | 0.288319456 | 0.420081832 | 0.079918 |

The Brier score validation results of the proposed EST-SATRON and existing algorithms are shown in Table 6, revealing the probabilistic reliability of the models. Here, the proposed EST-SATRON achieved a lower Brier score (0.19741) with a mean confidence of 0.38555 and a calibration error of 0.11445, indicating a relatively limited difference between predicted confidence and observed outcomes. However, the existing GRU, Bi-LSTM, and LSTM produced higher Brier scores of 0.23720, 0.25354, and 0.28832, respectively. Hence, the proposed approach provided more reliable heat-stress risk prediction outcomes.

### (d) **Stability assessment**

By considering the various stability-related factors, the robustness of the proposed EST-SATRON and existing algorithms is evaluated in this section.

**Table 7:** Stability assessment of the proposed EST-SATRON and prevailing algorithms

| Method | Explained Variance | PC | Error STD | Mean absolute bias | Maximum absolute error | Stability Score | Reliability Score |
| --- | --- | --- | --- | --- | --- | --- | --- |
| Proposed EST-SATRON | 0.8638 | 0.9602 | 0.0364 | 0.0312 | 0.1733 | 0.9648 | 0.9554 |
| ESN | -0.3488 | 0.0665 | 0.1147 | 0.0843 | 0.4405 | 0.8970 | 0.9227 |
| GRU | -0.0382 | 0.1871 | 0.1006 | 0.0872 | 0.4179 | 0.9085 | 0.8844 |
| Bi-LSTM | -0.0715 | 0.2726 | 0.1022 | 0.1044 | 0.4360 | 0.9072 | 0.8452 |
| LSTM | -0.3938 | -0.098 | 0.1166 | 0.0908 | 0.4500 | 0.8955 | 0.9096 |
| | | 9 | | | | | |

The reliability assessment for HS forecasting is showcased in Table 7. The proposed EST-SATRON obtained the highest Explained Variance (EV) (0.8638) and Pearson Correlation (0.9602), showcasing its ability to capture a greater proportion of the variability in heat-stress risk. Also, the proposed EST-SATRON achieved the lowest error STD (0.0364), mean absolute bias (0.0312), and maximum absolute error (0.1733), indicating low prediction variation. Further, the proposed EST-SATRON obtained the highest stability score (0.9648) and reliability score (0.9554). But, the traditional LSTM obtained the lowest EV and negative PC, with the highest error STD. Hence, the stability and reliability of the proposed approach were proven.

### 4.2.4 Ablation study

Here, the ablation study is done to reveal the specific contribution of the individual components of the proposed work to the overall performance. Basically, an ablation study is an experimental analysis that systematically modifies or removes individual components to showcase how much each component improves the results, supporting performance improvement claims.

**Table 8:** Ablation study of the proposed modules

| Ablation | MSE | RMSE | MAE | EOD | EODD | DIR | HRSG |
|---|---|---|---|---|---|---|---|
| Without OILGAT | 0.02748 | 0.16578 | 0.13344 | 0.12274 | 0.23231 | 0.84805 | 0.18259 |
| Without | 0.05163 | 0.22722 | 0.19543 | 0.63630 | 0.26197 | 0.82036 | 0.26142 |
| HSMEMM | | | | | | | |
| Without RSDML | 0.04902 | 0.19573 | 0.20299 | 0.49981 | 0.19807 | 0.79994 | 0.24930 |
| Without FCM | 0.04818 | 0.21951 | 0.18591 | - | - | - | - |
| Full Proposed Model | 0.01364 | 0.11192 | 0.09907 | 0.12378 | 0.15691 | 0.86094 | 0.18361 |

Table 8 illustrates the ablation study analysis of the proposed framework based on MSE, RMSE, MAE, EOD, EODD, DIR, and HRSG. Fairness-specific metrics, such as EOD, EODD, DIR, and HRSG, required the demographic/group-wise risk information provided by the relevant module (FCM). Therefore, these metrics were reported only when their required outputs were available, ensuring meaningful ablation analysis. The ablation results showcased that the full proposed model attained the best overall predictive performance with the lowest MSE (0.01364), RMSE (0.11193), MAE (0.09907), EOD (0.12378), EODD (0.15691), and HRSG (0.18361) while achieving the highest DIR (0.86094). In the proposed work, a novel OILGAT captured important feature interactions and relationships, improving the model’s ability to learn complex heat-stress patterns. Without OILGAT, the proposed work obtained MSE, RMSE, MAE, EOD, EODD, DIR, and HRSG of 0.05163, 0.22722, 0.19543, 0.63630, 0.26197, 0.82036, and 0.26142, respectively. The absence of OILGAT led to weaker feature-interaction learning, thereby increasing the error rate. Likewise, the proposed HSMEMM learned hidden and dynamic heat-stress patterns, thus enabling better representation of changing risk conditions. But, the absence of HSMEMM caused the largest predictive degradation. Here, the proposed RSDML provided fairness-aware learning, thereby maintaining balanced predictions across diverse groups. Also, the FCM enabled effective clustering of similar risk or demographic patterns, supporting more representative feature learning. Without RSDML, MSE rose to 0.04902, whereas EOD increased to 0.49981. Also, the lack of FCM increased RMSE to 0.21951, showing reduced predictive performance. Overall, the ablation study indicated that each major component contributed to the effectiveness of the proposed heat-stress forecasting framework.

## 4.3 Generalizability validation regarding an external dataset

To further illustrate the model’s generalizability, the proposed work’s performance is validated using the external sample set.

### 4.3.1 Numerical investigation with respect to performance metrics

For HS forecasting, the efficiency of the proposed EST-SATRON and existing algorithms is validated with respect to several qualitative factors.

**Table 9:** Generalizability analysis for HS forecasting

| Metrics | Proposed EST-SATRON | ESN | GRU | Bi-LSTM | LSTM |
| --- | --- | --- | --- | --- | --- |
| EOD | 0.1226 | 0.1975 | 0.362 | 0.493 | 0.7225 |
| EODD | 0.1565 | 0.3885 | 0.5105 | 0.6185 | 0.7215 |
| DIR | 0.8635 | 0.6275 | 0.5680 | 0.5060 | 0.4575 |
| RMSE | 0.3721 | 0.3831 | 0.4938 | 0.5451 | 0.6622 |
| MSE | 0.1384 | 0.1468 | 0.2438 | 0.2971 | 0.4385 |

Table 9 validates the performance of the proposed EST-SATRON and prevailing classifiers using an external sample set for HS forecasting. Here, the proposed EST-SATRON obtained EOD, EODD, DIR, RMSE, and MSE of 0.1226, 0.1565, 0.8635, 0.3721, and 0.1384, respectively. Nevertheless, the conventional Bi-LSTM had limited performance owing to the lack of a sufficient activation function. Also, the absence of transfer learning mainly affected the adaptability of the existing models in handling unseen samples. Therefore, the proposed approach had high generalizability in HS forecasting.

### 4.3.2 Robustness evaluation

In addition, the proposed HS forecasting framework’s robustness regarding the confidence interval, Brier score, and reliability is evaluated.

(a) **Confidence interval assessment**

The 95% confidence interval validation of the proposed EST-SATRON and prevailing classifiers is assessed using an external sample set for HS forecasting.

**Table 10:** CI analysis for HS forecasting based on MAE

| **MAE** | | | |
| --- | --- | --- | --- |
| **Algorithm** | **Value** | **CI Lower** | **CI Upper** |
| Proposed EST-SATRON | 0.110046461 | 0.105341065 | 0.114688221 |
| ESN | 0.248445587 | 0.228768331 | 0.268423514 |
| GRU | 0.271710428 | 0.257640832 | 0.286820801 |
| Bi-LSTM | 0.253831793 | 0.238661783 | 0.268276886 |
| LSTM | 0.261412818 | 0.247357954 | 0.275694113 |

Table 10 illustrates the 95% confidence interval results for MAE of the proposed EST-SATRON and existing algorithms. Here, the proposed EST-SATRON achieved the lowest MAE (0.11005) with a narrow confidence interval of (0.10534, 0.11469), showcasing low prediction error and precise performance estimation. However, the traditional ESN, GRU, Bi-LSTM, and LSTM exhibited considerably higher MAE values. Hence, the proposed approach had more accurate HS forecasting.

(b) **Brier score and reliability analysis**

According to several quantitative factors like calibration error, Brier score, stability score, and reliability score, the robustness of the proposed EST-SATRON is validated in this section.

**Table 11:** Reliability validation for HS forecasting

| Algorithm | Brier score | Mean Confidence | Calibration error | Maximum absolute error | Stability score | Reliability score |
| --- | --- | --- | --- | --- | --- | --- |
| Proposed EST-SATRON | 0.30971 | 0.2567 | 0.2432 | 0.4823 | 0.8957 | 0.8051 |
| ESN | 0.2499 | 0.3363 | 0.1636 | 0.4439 | 0.9095 | 0.8723 |
| GRU | 0.2634 | 0.3139 | 0.1860 | 0.4672 | 0.9062 | 0.8533 |
| Bi-LSTM | 0.2635 | 0.3196 | 0.1803 | 0.4717 | 0.9075 | 0.8541 |
| LSTM | 0.2741 | 0.4218 | 0.0781 | 0.4504 | 0.8936 | 0.9078 |

Table 11 illustrates the stability assessment of the proposed EST-SATRON and traditional approaches based on an external sample set. Here, the Brier score, mean confidence, calibration error, maximum absolute error, stability score, and reliability score achieved by the proposed EST-SATRON were 0.30971, 0.2567, 0.2432, 0.4823, 0.8957, and 0.8051, respectively. By continuously tuning the predictive performance with respect to the diverse populations, the proposed approach obtained impressive results. However, the existing GRU had limited performance owing to overfitting issues. Hence, the proposed approach had better efficiency and reliability in HS forecasting.

## 4.4 Comparative validation of the proposed work

Here, the comparative analysis of the proposed methodology and existing related studies is carried out.

**Table 12:** Comparative analysis

| Author’s name | Major goal | Dataset | Algorithm | Numerical results | Findings |
| --- | --- | --- | --- | --- | --- |
| Proposed study | Fairness analysis and optimization-aware HS forecasting | HS dataset | RSDML and EST-SATRON | **EOD:** 0.1234<br>**RMSE:** 0.1451<br>**MAE:** 0.1066 | High generalizability and trustworthiness. But, this framework had less scalability. |
| [26] | Meteorological factors-based heatstroke severity assessment | Heatstroke data | Random forest | **Average correlation coefficient:** 0.866 | Accurate severity prediction, but limited generalization. |
| [27] | Advanced DL -based heat-related impacts | Target heat-related health | Multiple time series forecasting | **MAE:** 0.34<br>**RMSE:** 0.80 | Robust forecasting outcomes, |
| | forecasting | variable and two covariates database | models | | nevertheless high computational complexity. |
| [28] | Meteorological and behavioral factors-based heat-related morbidity prediction | Heat-related data from Fire and Disaster Management Agency (FDMA) | Least squares method | **MAE:** 1.30 | Reliable estimation with minimum errors but lacks sufficient consideration of behavioral data. |
| [29] | Climate projections-based future heatwave-related morbidity prediction | European Centre for Medium-Range Weather Forecasts (ECMWF) | Extreme gradient boosting model | **RMSE:** 3.2359 | Accurate mortality prediction; however, it was sensitive to climate uncertainty. |
| [30] | Interpretable heat stroke prediction | Stroke Prediction Dataset | ANN | **Accuracy:** 95% | Explainable predictions, but limited |
| | framework | (SPD) | | | predictive robustness. |

Table 12 exhibits the comparative validation of the proposed work and several state-of-the-art studies regarding HS forecasting. The proposed framework adopted feature interaction graph construction and hidden dynamic analysis to improve the forecasting performance. Also, the inclusion of TL aided in improving the model’s adaptability. Here, the proposed approach obtained EOD, RMSE, and MAE of 0.1234, 0.1451, and 0.1066, respectively. In the same way, the existing approaches utilized various techniques, such as the least squares method, Artificial Neural Network (ANN), and random forest, to perform HS forecasting. The existing ANN [30] obtained an accuracy of 95%. However, this existing framework had limited predictive robustness. Likewise, the traditional least squares method [28] obtained a higher MAE (1.30), showcasing poor prediction performance. Overall, the proposed work had higher reliability and trustworthiness than existing studies.

## 5. CONCLUSION

Here, this paper proposed an effective fairness analysis and optimization-aware HSRF system using RSDML and EST-SATRON. By enabling fairness-aware HSRF using RSDML, the proposed work minimized unbiased outcomes, thus resulting in effective personalized interventions. Therefore, the experimental results showed that the proposed RSDML obtained a cumulative reward and convergence rate of -9.63600 and 91.06, respectively. Also, to enhance the generalizability of HS forecasting across diverse demographic groups and environmental conditions, the TL was integrated with the proposed EST-SATRON. Here, the proposed EST-SATRON obtained EOD, DIR, and RMSE of 0.1234, 0.861, and 0.145, respectively. Also, to analyse the hidden feature variations across physiological data, an effective HSMEMM was employed, thus resulting in accurate heat stress condition modelling. Similarly, the proposed HSMEMM obtained transition entropy and perplexity of 1.499 and 0.920, respectively. To ensure transparency, feature interpretation was carried out using SHADCP with a local fidelity of 0.896. Overall, the proposed HS forecasting framework efficiently identified the high-risk individuals, thereby providing intelligent and personalized interventions.

**Practical implications:** The proposed approach enables earlier identification of heat-risk-vulnerable individuals, thereby providing personalized intervention. Moreover, the proposed accurate HS forecasting framework supports various applications, such as sports authorities, workplace safety, healthcare, and heatwave management, in identifying high-risk individuals who may require additional heat-protection measures.

**Future scope:** Thus, research will concentrate on integrating wearable sensors and real-time Internet-of-Things (IoT) environmental data streams in the future to ensure continuous heat stress risk assessment. In the future, federated learning strategies and multimodal physiological data integration will be established to enhance scalability and transparency of the prediction model.

## Declaration of Interest Statement

**Conflict of interest:** The authors declare that they have no conflict of interest.

**Ethical approval:** This article does not contain any studies with human participants or animals performed by any of the authors.

**Consent of publication:** Not applicable.

**Availability of data and materials:** The data and material generated during and/or analyzed during the current study are available from the corresponding author on reasonable request.

**Competing interests:** The authors declare that they have no competing interests

**Funding**: This work has no funding resource.

**Author’s contributions:** All authors contributed to the study conception and design. Material preparation, data collection and analysis were performed by [*1]**First A. Author,** [2]**Second B. Author.** The first draft of the manuscript was written by [*1]**First A. Author** and all authors commented on previous versions of the manuscript. All authors read and approved the final manuscript.

**Acknowledgement:** We thank the anonymous referees for their useful suggestions